%% file: main.tex
\documentclass[10pt,twocolumn,letterpaper]{article}
\PassOptionsToPackage{table}{xcolor}
\ifdefined\MooMReview
  \usepackage[review]{iccv}
\else
  \usepackage[pagenumbers]{iccv}
\fi
\usepackage{booktabs,multirow,graphicx,amsmath,amssymb,microtype}
\usepackage{placeins,stfloats}
\usepackage{flushend}
\usepackage[table]{xcolor}
\input{brand}
\definecolor{MooMTint}{HTML}{EAF6F3}
\definecolor{iccvblue}{rgb}{0.21,0.49,0.74}
\usepackage[pagebackref,breaklinks,colorlinks,allcolors=iccvblue]{hyperref}
\def\paperID{*****}
\def\confName{ICCV}
\def\confYear{2027} 
\title{\MooMName: A Unified Multimodal Motion Engine for Heterogeneous Humanoids}
\author{Tianyu Xiong\qquad Yi Lu\qquad Qiu Shen\textsuperscript{\(\dagger\)}\qquad Xun Cao\\[3pt]
{\small School of Electronic Science and Engineering, Nanjing University, Nanjing 210023, China}\\[-1pt]
{\small \href{mailto:tianyuxiong@smail.nju.edu.cn}{tianyuxiong@smail.nju.edu.cn}\qquad \textsuperscript{\(\dagger\)}Corresponding author}}

\input{tables/layout}
\hypersetup{pdftitle={MooM: A Unified Multimodal Motion Engine for Heterogeneous Humanoids},pdfauthor={Tianyu Xiong, Yi Lu, Qiu Shen, Xun Cao}}
\makeatletter
\patchcmd{\@maketitle}{\vspace*{24pt}}{\vspace*{10pt}}{}{}
\makeatother
\begin{document}
\twocolumn[{%
  \maketitle
  \input{figs/teaser}}]
\input{sec/0_abstract}
\input{sec/1_intro}
\input{sec/2_related}
\input{sec/3_method}
\input{sec/4_experiments}
\FloatBarrier

\input{sec/5_conclusion}\par

\clearpage
\makeatletter
\global\@colht\textheight
\global\@colroom\textheight
\global\vsize\textheight
\makeatother
{\small
\interlinepenalty=10000 
\flushcolsend
\bibliographystyle{ieeenat_fullname}
\bibliography{main}
}

\input{supplement}

\end{document}

%% file: brand.tex
\definecolor{MooMBlue}{HTML}{3B527E}
\definecolor{MooMTeal}{HTML}{147C80}
\definecolor{MooMPurple}{HTML}{72589A}
\newcommand{\MooMName}{{\LARGE\upshape\bfseries\textcolor{MooMBlue}{M}\textcolor{MooMTeal}{oo}\textcolor{MooMPurple}{M}}}
\newcommand{\MooMExpansion}{\textbf{\textcolor{MooMBlue}{Many}-to-\textcolor{MooMTeal}{one}, \textcolor{MooMTeal}{one}-to-\textcolor{MooMPurple}{Many}}}

%% file: tables/layout.tex
\ExplSyntaxOn
\cs_new:Npn \PaperPaddingCount #1 { \int_eval:n { 2 * \tl_count:n {#1} } }
\ExplSyntaxOff
\newcommand{\PaperPanel}[1]{\par\smallskip\noindent\makebox[\linewidth][l]{\bfseries #1}\par\nobreak}
\newsavebox{\PaperPanelBox}
\newcommand{\PaperGrid}[2]{%
  \sbox{\PaperPanelBox}{\begin{tabular}{#1}#2\end{tabular}}%
  \ifdim\wd\PaperPanelBox<\linewidth
    \addtolength{\tabcolsep}{\dimexpr(\linewidth-\wd\PaperPanelBox)/\PaperPaddingCount{#1}\relax}%
    \sbox{\PaperPanelBox}{\begin{tabular}{#1}#2\end{tabular}}%
  \fi
  \typeout{Panel width \the\wd\PaperPanelBox; available \the\linewidth}%
  \noindent\makebox[\linewidth]{%
    \ifdim\wd\PaperPanelBox>\linewidth
      \resizebox{\linewidth}{!}{\usebox{\PaperPanelBox}}%
    \else
      \usebox{\PaperPanelBox}%
    \fi}\par}

%% file: figs/teaser.tex
\vspace*{-16pt}
\noindent\begin{minipage}{\textwidth}
\centering
\makeatletter\let\Gread@transgrouptrue\Gread@transgroupfalse\makeatother
\includegraphics[width=.94\linewidth]{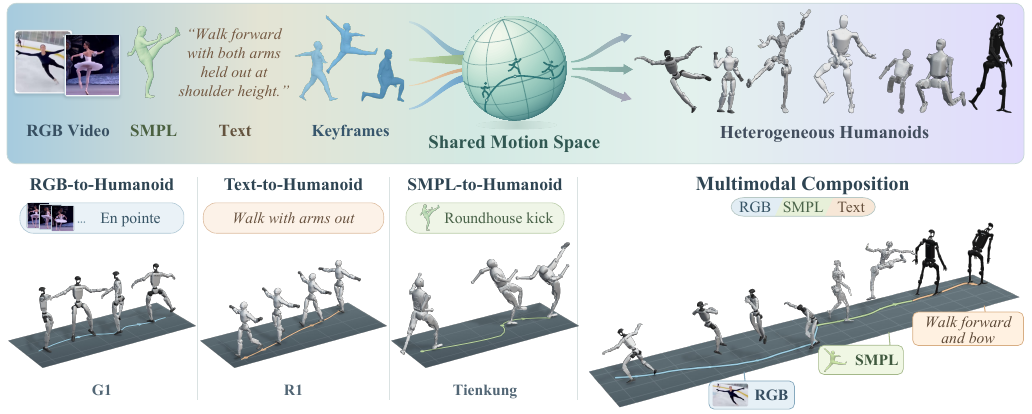}
\refstepcounter{figure}\label{fig:teaser}
\par\vspace{2pt}
\noindent\parbox{\linewidth}{\small Figure~\thefigure. \textbf{MooM unifies four motion modalities across heterogeneous humanoids.} \emph{Top:} Monocular RGB video, SMPL motion capture, text, and sparse keyframes map into a shared motion space read out by lightweight body-specific decoders. \emph{Bottom:} Individual modalities drive distinct robots, and a composed sequence seamlessly links observed video and SMPL with text-driven continuation.}
\end{minipage}\par\vspace{4pt}

%% file: sec/0_abstract.tex
\begin{abstract}
Scaling humanoid control requires executable motion across diverse inputs and robot morphologies. Yet conventional pipelines first reconstruct or generate human motion and then retarget it to each robot, creating an information bottleneck that can compound errors across two inference stages. We present \textbf{MooM}, a unified motion engine whose \mbox{\MooMExpansion} architecture maps monocular video, SMPL motion capture, text, and sparse keyframes into a shared space from which lightweight decoders directly predict robot joint trajectories. We jointly train observation encoders and robot decoders under cross-embodiment kinematic supervision, using one-way stop-gradient alignment to anchor visual features to motion capture. With this interface frozen, a heading-local diffusion prior with grouped channel masks unifies text-driven synthesis, keyframe control, and cross-modal continuation without generating intermediate SMPL sequences. Across four benchmarks, MooM improves pose accuracy, kinetic fidelity, and keyframe adherence over retargeting pipelines, with pose gains persisting in closed-loop G1 tracking in MuJoCo. Training just one decoder on motion capture extends all four modalities to a new humanoid. \mbox{Project page: \href{https://bear-ty.github.io/MooM_web}{\textbf{MooM}}}.
\end{abstract}

%% file: sec/1_intro.tex
\section{Introduction}
\label{sec:intro}

General-purpose whole-body control for humanoid robots requires large, diverse collections of physically executable motions. These motions may come from monocular video, 3D motion capture, natural language, or sparse keyframes, while the robots that perform them differ in link proportions, joint topology, and degrees of freedom. Ideally, a single motion engine would accept any of these inputs, compose them over time, and produce coordinated trajectories for different bodies (Fig.~\ref{fig:teaser}). In practice, motion pipelines remain fragmented along both axes, with separate estimation or generation models for different inputs and repeated retargeting for each robot.

At inference, a video estimator~\cite{shin2024wham,shen2024gvhmr,wang2024tram,iqbal2025genmo} or motion generator~\cite{chen2023mld,tevet2023mdm,iqbal2025genmo} typically produces a human trajectory in SMPL~\cite{loper2015smpl}, which a retargeter then fits to each robot via inverse kinematics or trajectory optimization~\cite{ze2025gmr,omniretarget2025}. Given only this trajectory, the retargeter cannot revisit the video to resolve an ambiguous wrist position. Even a close fit can preserve an upstream depth error, while differences in limb proportions can introduce further errors during fitting. In generation, the human motion model commits to the timing and reach of a gesture before accounting for the robot's physical limits.

BeyondRetarget~\cite{beyondretarget} addresses this bottleneck in monocular video by predicting robot joint trajectories directly from visual features, allowing kinematic errors on the target bodies to shape the learned representation. Can a single motion space support both multimodal motion recovery and conditional generation, with each robot using the same decoder for both tasks? On the observation side, monocular video leaves depth uncertain, whereas motion capture provides reliable 3D geometry. Aligning the two modalities symmetrically risks pulling the motion capture representation toward noisy visual estimates. On the generation side, a video specifies a single performance, whereas a caption or a few poses admit many valid trajectories. The shared representation must therefore preserve the details of an observed performance while leaving the generator free to choose how to move between sparse constraints.

We address both challenges with \textbf{MooM}, a unified multimodal motion engine built around a \emph{many-to-one, one-to-many} interface (Fig.~\ref{fig:teaser}). A shared pose code represents articulation at each frame independently of the target joint layout. For both observed and generated motion, each robot's lightweight decoder maps this code directly to joint angles, while a separate root trajectory places the body in the world.

We train MooM in two stages. In Stage~1, both observation encoders and all robot decoders learn from kinematic errors on the target bodies, while \textbf{asymmetric stop-gradient alignment} updates only the visual branch so that motion capture anchors the shared space. In Stage~2, we freeze this interface and train a \textbf{heading-local latent diffusion prior}. A fusion layer with a zero-initialized output projection conditions the prior on three independently masked groups of channels covering pose, height and tilt, and planar motion. A sparse keyframe can thus fix the body configuration while leaving speed free, whereas an observed prefix supplies both pose and velocity for continuation.

We evaluate MooM on EMDB~\cite{kaufmann2023emdb}, 3DPW~\cite{vonmarcard20183dpw}, MotionPRO~\cite{motionpro}, and HumanML3D~\cite{guo2022humanml3d}. Our contributions are threefold.
\begin{itemize}
\item \textbf{Unified direct robot motion generation.} MooM brings four input modalities into a shared motion space learned under cross-embodiment kinematic supervision. Lightweight decoders directly predict robot joint trajectories from both observed and generated motion, bypassing separate per-robot retargeting.
\item \textbf{Asymmetric alignment and masked latent diffusion.} A representation grounded in motion capture supports text synthesis, keyframe control, and cross-modal continuation without generating an intermediate SMPL sequence.
\item \textbf{Efficient adaptation across embodiments.} We extend all four modalities to Fourier N1 by training only a new decoder on motion capture for 10.5 minutes.
\end{itemize}

%% file: sec/2_related.tex
\section{Related Work}
\label{sec:related}
\paragraph{Recovering motion from video.}
Recovering a trajectory in a fixed world frame requires separating camera motion from body motion. GLAMR~\cite{yuan2022glamr} infers global motion from local estimates, and SLAHMR~\cite{ye2023slahmr} jointly optimizes human and camera trajectories. TRAM~\cite{wang2024tram}, WHAM~\cite{shin2024wham} and GVHMR~\cite{shen2024gvhmr} use camera motion or gravity to constrain this decomposition. MooM uses camera motion to place the root in the world and learns articulation from visual features under robot kinematic supervision.

\paragraph{From human demonstrations to robot motion.}
Retargeting translates human motion into joint configurations subject to the proportions and limits of the target body. GMR~\cite{ze2025gmr} provides a broadly applicable inverse kinematics pipeline. OmniRetarget~\cite{omniretarget2025} uses an interaction mesh, while UMR~\cite{cao2026unifiedmotionretargetinghumanoids} learns point cloud correspondences. Learned retargeters such as NMR~\cite{zhao2026make} amortize inference for a trained body. Closed-loop execution feedback can further improve the executability of reference motions~\cite{xiong2026trackback}. BeyondRetarget~\cite{beyondretarget} uses morphology-aware supervision to predict robot motion directly from video. In MooM, kinematic supervision across multiple robots shapes a shared motion space for four input modalities. Each robot uses the same decoder for both recovered and generated motion. Whole-body trackers~\cite{luo2023phc,he2024h2o,he2024omnih2o,luo2026sonic} address the complementary problem of following a given reference under physical constraints. MooM focuses on generating that reference directly for each body, aiming to preserve the poses and dynamics of the intended motion.

\paragraph{Controllable motion generation.}
Denoising in motion space~\cite{tevet2023mdm}, diffusion in a learned latent space~\cite{chen2023mld} and masked token modeling~\cite{guo2024momask} offer different ways to generate human motion from language. Generalist models~\cite{zhang2024lmm,iqbal2025genmo} broaden the range of conditions. In particular, GENMO treats estimation as generation under tight constraints and supports sparse 3D keyframes. Its output is a human motion, which can be retargeted to multiple robots. In MooM, the common representation is learned from errors measured on the target bodies before the generative prior is trained. 

\paragraph{Language-driven humanoids.}
Recent methods also generate motion directly for robots. TextOp~\cite{xie2026textop} generates short trajectories as commands arrive and tracks them on hardware. PartiGen~\cite{huang2026partigen} fuses part and whole-body features and predicts when motion ends. MooM uses the same robot decoders for language, sparse poses, and visual demonstrations. A recovered sequence therefore supplies the context for a language-guided continuation in the same coordinates. Both parts of the motion pass through the same decoder on each target body.

%% file: sec/3_method.tex
\section{Method}
\label{sec:method}
\subsection{A common interface for robot motion}
\label{sec:method_repr}
We predict joint angles $\mathbf q_t^{(k)}\in\mathbb R^{D_k}$, root positions $\mathbf p_t^{(k)}\in\mathbb R^3$ and root orientations $\mathbf O_t^{(k)}\in SO(3)$ for each robot $k$. The number of joints $D_k$ and the mapping from angles to limb positions depend on the body. For instance, the same raised hand may require different shoulder and elbow rotations on two robots. We represent the articulation by a shared vector $\mathbf z_t\in\mathbb R^{256}$ with a decoder~$\Psi_k$ for each robot,
\begin{equation}
\hat{\mathbf q}_t^{(k)}=\Psi_k(\mathbf z_t),\qquad k=1,\ldots,K.
\label{eq:readout}
\end{equation}
We recover root position and orientation separately so that the same articulation can be placed at different positions and headings. Since the pose dimension is independent of $K$, we can add a robot by training only a lightweight decoder with its kinematic model, keeping the encoders and motion prior fixed.

The two training stages in Fig.~\ref{fig:arch} differ in how we obtain the pose code. We first learn to \emph{recover} a sequence $\mathbf Z=(\mathbf z_t)_{t=1}^T$ from observations and train the robot decoders. We then learn to \emph{sample} a sequence together with its root motion. At inference, both paths use Eq.~\eqref{eq:readout} to decode a single sequence for all requested robots.

\input{figs/arch}

\subsection{Learning from paired observations}
\label{sec:method_stage1}
\paragraph{Observation encoders.}
We concatenate visual and motion features from a frozen TRAM-VIMO backbone~\cite{wang2024tram} with its estimates of local pose and shape. A trainable adapter projects each frame and applies temporal residual blocks to obtain $\mathbf Z^{\mathrm{rgb}}$. The motion capture branch encodes SMPL pose and shape together with joint coordinates computed by forward kinematics in the pelvis frame. A frame encoder and temporal convolutions yield $\mathbf Z^{\mathrm{smpl}}$. Each robot decoder uses a residual multilayer perceptron to map either sequence to its joint angles.

\paragraph{Asymmetric stop-gradient alignment.}
The two observations describe the same movement but carry different uncertainties. In a frontal view, for example, the distance a hand reaches toward the camera may be ambiguous even when its 3D location is well determined by motion capture. We use the SMPL code as the target of the visual adapter. Let $\mathcal V$ contain the valid frames, and let $\rho$ average the smooth-$L_1$ penalty over the 256 channels of a vector. We align the two codes by minimizing
\begin{equation}
\mathcal L_{\mathrm{align}}
= \frac{1}{|\mathcal V|}\sum_{t\in\mathcal V}
\rho\!\left(\mathbf z_t^{\mathrm{rgb}}
- \operatorname{sg}(\mathbf z_t^{\mathrm{smpl}})\right).
\label{eq:align}
\end{equation}
The stop-gradient operator $\operatorname{sg}$ applies only to this loss. The SMPL encoder continues to learn from the kinematic errors of all robots. This distinction lets the target evolve as the decoders improve, without asking the SMPL branch to predict visual uncertainty.

\paragraph{Supervision across bodies.}
Following BeyondRetarget~\cite{beyondretarget}, we supervise 18 semantic landmarks on the pelvis, torso, and limbs without paired robot trajectories. For each landmark $j$ with parent $\pi(j)$, let $\mathbf d_{t,j}$ denote the human segment vector from parent to child at frame $t$ and $\mathbf y_{t,j}^{(k)}$ the target position on robot $k$ relative to the reference pelvis. Let $\gamma_j^{(k)}$ be the fixed scale factor for segment $j$ on robot $k$. Starting at the pelvis, $\mathbf y_{t,0}^{(k)}=\mathbf 0$, we obtain the remaining targets recursively,
\begin{equation}
\mathbf y_{t,j}^{(k)}
= \mathbf y_{t,\pi(j)}^{(k)} + \gamma_j^{(k)}\,\mathbf d_{t,j}.
\label{eq:target}
\end{equation}
This scaling adjusts the target wrist and ankle positions to the robot's limb lengths while preserving the observed segment directions. We adjust the torso landmark separately to match each robot's geometry.

We use differentiable forward kinematics to compute the predicted landmarks and compare the 17 non-root positions in the pelvis frame. For orientation, we compare local segment frames, using the principal axis when the target does not determine a full frame.

For robot $k$ and source modality $s\in\{\mathrm{rgb},\mathrm{smpl}\}$, let $\ell_{k,s}$ denote the kinematic loss on $\Psi_k(\mathbf Z^s)$. It combines position and orientation errors with landmark velocity and acceleration errors, normalized joint acceleration and joint-limit penalties. Both branches use the reference root. Averaging over robots and modalities gives
\begin{equation}
\mathcal L_{\mathrm{obs}}
= \frac{1}{2K}\sum_{k=1}^{K}
  \bigl(\ell_{k,\mathrm{rgb}}+\ell_{k,\mathrm{smpl}}\bigr)
  + \lambda\,\mathcal L_{\mathrm{align}}.
\label{eq:stage1}
\end{equation}
We set $\lambda=0.1$. Each robot's kinematic loss sends gradients through its decoder to both encoders. This enables end-to-end optimization from observation features to robot joint angles across morphologies. See the supplement for loss weights and head calibration.

\paragraph{Placing the robot in the world.}
For video, we transform the estimated camera-relative root using the DROID-SLAM trajectory~\cite{teed2021droid}. We smooth translation, rotation and joint angles with a fixed Savitzky--Golay filter. For motion capture, the source root is transferred at the target body's scale. We evaluate optional contact refinement separately on flat ground. These operations leave the shared pose encoder unchanged.

\subsection{Generating motion in the learned space}
\label{sec:method_stage2}
A request to walk forward leaves the starting point and facing direction unspecified. It may also leave the arm motion open unless a keyframe constrains it. We separate these freedoms. Local coordinates remove the choice of planar placement, while a channel mask indicates what is observed at each frame.

\paragraph{Motion in the current heading frame.}
With the SMPL encoder and robot decoders frozen, the prior learns in a space shaped by robot kinematics. We pair each pose sequence $\mathbf Z$ with root translation and rotation. Let $\psi_t$ be its yaw and $\mathbf R_t$ the rotation by $-\psi_t$ about the vertical axis. We omit the body index $k$ and normalize planar velocity $\mathbf v_t$ and relative pelvis height $h_t$ by body height $H$. For frame rate $f$ and neutral pelvis height $h_{\mathrm{ref}}$, we obtain
\begin{equation}
\begin{aligned}
\mathbf v_t &= \tfrac{f}{H}
   [\mathbf R_t(\mathbf p_t-\mathbf p_{t-1})]_{xy},\\
h_t &= (p_{t,z}-h_{\mathrm{ref}})/H,\\
\mathbf u_t &= [\mathbf v_t,h_t,\Delta\psi_t,
  r_6(\mathbf R_t\mathbf O_t)].
\end{aligned}
\label{eq:root}
\end{equation}
Here $\Delta\psi_t$ is the wrapped yaw increment and $r_6$ is the continuous 6D rotation representation~\cite{zhou2019continuity}. The ten root channels and the pose code together form the motion state $\mathbf x_t=[\mathbf z_t,\mathbf u_t]\in\mathbb R^{266}$. We set the first increments to zero. From the initial position and yaw, we integrate the turns and rotate velocities back into world coordinates. Each target robot's height $H$ rescales the displacements and vertical offsets. We add its own $h_{\mathrm{ref}}$ to recover pelvis height. A single sample can thus be placed at the end of an observed trajectory without resampling.

\paragraph{Decoupled channel masking and keyframe fusion.}
After standardizing $\mathbf X=(\mathbf x_t)_{t=1}^T$ channel by channel, we use three bits $\mathbf m_t$ to specify which parts of each frame are known. The bits select articulation (256 channels), height and tilt (7), and planar velocity and turn (3), respectively. Broadcasting each bit to its channels gives $\mathbf M_t\in\{0,1\}^{266}$. A continuous prefix can specify all three groups, whereas a sparse pose reveals only the first two. For example, a mid-stride keyframe fixes the leading leg and pelvic tilt but leaves the prior free to infer walking speed from the caption and the other poses.

At diffusion step $\tau$, we combine clean observations $\mathbf c_t$ with a noisy state $\mathbf x_{\tau,t}$. We keep the known values in $\mathbf b_t$ and add a feature $\mathbf a_t$ that also encodes which channels are known,
\begin{equation}
\begin{aligned}
\mathbf b_t &= \mathbf M_t\odot\mathbf c_t,\\
\widetilde{\mathbf x}_{\tau,t}
  &= \mathbf b_t+(\mathbf 1-\mathbf M_t)\odot\mathbf x_{\tau,t},\\
\mathbf a_t &= \mathbf 1_{\{\mathbf m_t\ne\mathbf 0\}}\,
             F([\mathbf b_t,\mathbf m_t]).
\end{aligned}
\label{eq:condition}
\end{equation}
Here $\odot$ denotes elementwise multiplication and $\mathbf 1$ is an all-ones vector. The denoiser input $\widetilde{\mathbf x}_{\tau,t}$ combines clean observations with noisy values on the remaining channels. Providing $\mathbf m_t$ alongside $\mathbf b_t$ lets the two-layer network $F$ distinguish missing values from observed zeros. We initialize its output projection to zero and add $\mathbf a_t$ to the diffusion step embedding only on frames with observations. These conditions guide every step without overwriting the final prediction.

\paragraph{Prior architecture and training.}
Our Transformer denoiser uses rotary positional embeddings~\cite{su2024roformer} for temporal order and cross-attention to language features from a frozen T5 encoder~\cite{raffel2020t5}. We use forward diffusion~\cite{ho2020ddpm} with a cosine noise schedule~\cite{nichol2021improved} and predict the clean sequence as in MDM~\cite{tevet2023mdm}. Training mixes text-only examples, sparse poses, continuous endpoints and local velocity conditions. To weight pose and root equally despite their different dimensions, $\ell_{\mathrm{rec}}$ sums their separate mean squared errors. We add two temporal losses with noise-dependent weights,
\begin{equation}
\mathcal L_{\mathrm{gen}} =
\mathbb E\!\left[
  \ell_{\mathrm{rec}}+\alpha_\tau\,\ell_{\mathrm{path}}
                   +\beta_\tau\,\ell_{\mathrm{edge}}
\right].
\label{eq:diff}
\end{equation}
A small velocity bias can accumulate into position drift over a long walk. The path loss $\ell_{\mathrm{path}}$ measures the $L_1$ error of integrated root positions in units of body height, with $\alpha_\tau=0.2$ for $\tau<250$ and zero otherwise. To penalize abrupt changes in speed near mask transitions, $\ell_{\mathrm{edge}}$ compares first and second temporal differences there, with $\beta_\tau=1$ for $\tau<500$ and zero otherwise.

\paragraph{Sampling and composition.}
We apply classifier-free guidance~\cite{ho2022cfg} to text during deterministic DDIM sampling~\cite{song2021ddim}. At each step, we predict the clean motion twice, once with text ($\hat{\mathbf X}_0^{\mathrm{text}}$) and once without it ($\hat{\mathbf X}_0^{\varnothing}$), keeping the motion conditions identical. We combine these predictions with guidance scale $w$,
\begin{equation}
\hat{\mathbf X}_0=\hat{\mathbf X}_0^{\varnothing}
+w\bigl(\hat{\mathbf X}_0^{\mathrm{text}}-\hat{\mathbf X}_0^{\varnothing}\bigr).
\label{eq:guide}
\end{equation}
For continuation, we encode the end of an observed clip, mark it as a known prefix and sample a continuation in the same heading frame. The prefix conveys limb phase and velocity that rigid alignment at a single frame cannot supply. We reuse the denoised sequence for every requested body.

%% file: figs/arch.tex
\begin{figure*}[t]
\centering
\makeatletter\let\Gread@transgrouptrue\Gread@transgroupfalse\makeatother
\includegraphics[width=\textwidth]{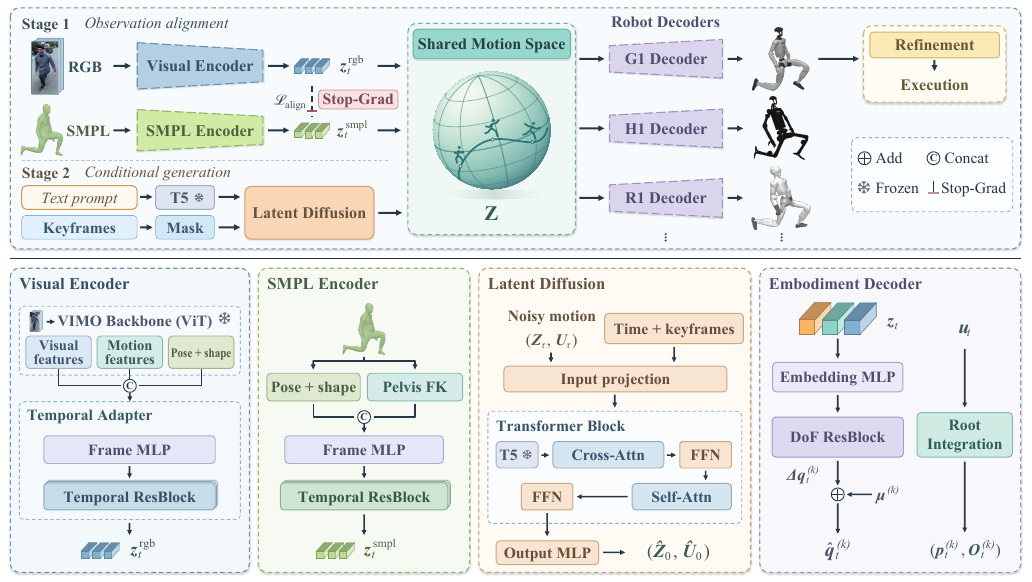}
\caption{\textbf{MooM architecture.} Top, both encoders learn from robot kinematics, while alignment updates only the visual adapter. Diffusion uses the frozen representation. Bottom, the denoiser predicts clean pose and root sequences $\hat{\mathbf X}_0=(\hat{\mathbf Z}_0,\hat{\mathbf U}_0)$. Each decoder predicts joint angles directly from the shared pose code without a separate retargeting step. Root motion is integrated separately.}
\label{fig:arch}
\end{figure*}

%% file: sec/4_experiments.tex
\section{Experiments}
\label{sec:exp}
\subsection{Experimental setup}
\label{sec:exp_setup}
We first evaluate reconstruction, generation, and simulated tracking on Unitree G1. We then hold the inputs fixed and vary the robot to measure how pose accuracy and computational cost change across bodies.

\paragraph{Training.}
We train the observation encoders and eight robot decoders on BEDLAM~\cite{black2023bedlam} and Human3.6M~\cite{ionescu2014h36m} videos paired with SMPL annotations in TRAM format~\cite{wang2024tram}. We train the motion prior on HumanML3D~\cite{guo2022humanml3d}. The denoiser has 52.5M trainable parameters. One checkpoint serves text, keyframe, and continuation tasks.

\paragraph{Reconstruction and tracking data.}
We use 25 sequences from EMDB-2, 17 from EMDB-1~\cite{kaufmann2023emdb}, and 37 test tracks from 3DPW~\cite{vonmarcard20183dpw}, with the annotated valid frames on EMDB and the WHAM~\cite{shin2024wham} mask on 3DPW. Each frontend retains its own crops. All methods share camera intrinsics and a DROID-SLAM trajectory. We transform the camera-frame predictions of GVHMR and GENMO into this common world frame and initialize GMR at its first target pelvis pose. This places the robot in the scene even when the actor starts far from the world origin.

Reconstruction can be evaluated in the recorded scene, whereas tracking depends on the height of the ground under each foot. A flat simulator cannot reproduce steps or slopes, and a drifting camera can shift the estimated ground height. For tracking observed motion, we use MotionPRO~\cite{motionpro}, which synchronizes video, motion capture, and foot pressure on a common floor. We follow the BeyondRetarget~\cite{beyondretarget} protocol, splitting 12 recordings of one held-out performer into 362 clips.

\paragraph{Generation.}
Each HumanML3D run scores 4,640 items in complete batches. We average text results over five seeds and draw one sample per item for each keyframe setting. MooM uses 50 DDIM steps and a guidance scale of 2.5.

\input{tables/paper_T1_geometry.tex}
\input{tables/paper_T2_tracking.tex}

\paragraph{Pose and motion.}
We match 18 landmarks adjusted for robot proportions~\cite{beyondretarget}. PA and Local measure mean landmark error after per-frame similarity alignment and pelvis translation removal, respectively. We fit one rigid transform to all frames of a 100-frame window (WA$_{100}$) or its first two frames (W$_{100}$). RTE normalizes root error by path length. TDE and EDE measure torso and extremity direction errors in degrees. Discrete Fr\'echet distance compares pelvis-relative trajectories. Fail$_{65}$ is the fraction of 200-frame windows with mean PA above 65\,mm. Jitter measures jerk in $10\,\mathrm{m/s^3}$, Accel measures acceleration error in $\mathrm{mm/frame^2}$, and FS measures foot sliding in mm per support frame. Limits reports the percentage of joint coordinates outside their range.

\paragraph{Tracking.}
We track G1 references with SONIC v1.1~\cite{luo2026sonic} in MuJoCo. Success rate (SR) measures completion within tracking thresholds. Over executed frames, Exec.\ PA compares the simulated pose to the human target on MotionPRO, and PA-Track compares it to each method's reference for generation. For each generation setting we track 128 motions, excluding sources and mirrors used in the checkpoint comparison (supplement).

\subsection{Recovering motion from observations}
\label{sec:exp_rgb}
\paragraph{Monocular video accuracy.}
On EMDB-2, MooM reduces G1 pose error from 49.79\,mm for GVHMR~\cite{shen2024gvhmr} with GMR~\cite{ze2025gmr} and 51.31\,mm for GENMO~\cite{iqbal2025genmo} with GMR to 39.36\,mm (Table~\ref{tab:geometry}a). The improvement over GVHMR with GMR holds on 24 of 25 sequences. On EMDB-1 and 3DPW, the gain persists under the Local metric, which retains differences in body orientation and scale.

\paragraph{Pose accuracy and temporal stability.}
The visual adapter retains access to image and motion features alongside the estimated human pose. The pose gain is already apparent before filtering, at 39.58\,mm PA on EMDB-2. Smoothing changes PA by just 0.22\,mm while reducing jitter more than thirteenfold and almost halving foot sliding.

\paragraph{Retargeting motion capture.}
Ground-truth SMPL isolates the mapping from observed articulation to robot joints (Table~\ref{tab:geometry}b). MooM reduces PA from 39.21\,mm for GMR and 43.70\,mm for OmniRetarget~\cite{omniretarget2025} to 23.42\,mm. It also achieves the lowest torso and extremity direction errors. Both MooM and UMR~\cite{cao2026unifiedmotionretargetinghumanoids} have zero failed windows. Matching segment directions preserves the gesture even when arm length changes the hand path.

\begin{figure*}[t]
\centering
\includegraphics[width=\textwidth]{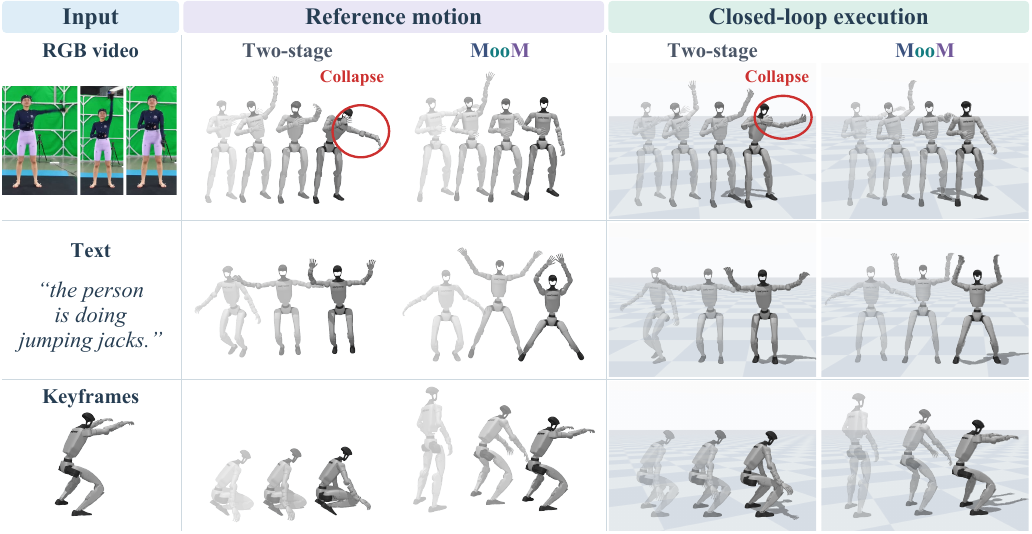}
\caption{\textbf{From three motion inputs to closed-loop execution on G1.} Two-stage baselines pair GMR with GVHMR for video and GENMO for text and keyframes. Lighter poses show earlier instants, offset for clarity. Red circles mark local pose collapse during an arm circle. The last row uses text and five keyframes. We show the middle keyframe on G1.}
\label{fig:qual}
\end{figure*}

\subsection{From reference motion to execution}
\label{sec:exp_smpl}
\paragraph{Video.}
As the left hand returns to the hip in Fig.~\ref{fig:qual}, the GVHMR and GMR reference tilts sideways with the arm still extended. The controller follows this reference, leaving the hand near shoulder height. With MooM, the hand completes the downward swing in both the reference and the simulation.

On MotionPRO, G1 completes 342 of 362 MooM clips, matching the count reported for WHAM with NMR (Table~\ref{tab:tracking}). Executed PA falls from the reported 41.77\,mm for GVHMR with GMR to 39.01\,mm for MooM. BeyondRetarget~\cite{beyondretarget}, trained on MotionPRO, reports 35.04\,mm.

\paragraph{Motion capture.}
The direct decoder achieves the lowest executed error in the SMPL group, 28.05\,mm compared with 35.93\,mm for GMR. Optional contact refinement reduces sliding from 1.52 to 0.72\,mm per support frame and raises completion from 95.03\% to 96.41\%. With refinement, G1 completes 349 clips at 28.80\,mm executed PA, compared with 347 clips at 35.93\,mm reported for GMR.

\subsection{Text and keyframe generation}
\label{sec:exp_text}
\paragraph{Motion semantics and dynamics.}
For the HumanML3D evaluator~\cite{guo2022humanml3d}, we construct a 22-joint human proxy from robot landmarks. We report top-three retrieval (R@3), distribution distance (FID) and variation per prompt (MMod.). This conversion gives nonzero FID even for reference motion decoded on G1. We adapt kinetic FID (FID$_k$)~\cite{li2021aist} to velocity and acceleration features from all 18 robot landmarks. Our physical foot contact score (PFC)~\cite{tseng2023edge} weights bilateral foot motion by normalized pelvis acceleration.

\paragraph{Separating generation from retargeting.}
MooM gains 13.5 percentage points in R@3 over GENMO with GMR (Table~\ref{tab:text_main}a). G1 completes 117 of 128 motions, up from 112, and mean tracking error falls from 29.62 to 21.43\,mm.

On the \emph{same} GENMO samples, replacing GMR with MooM's SMPL branch raises R@3 from 60.12\% to 66.63\% and cuts jitter from 17.74 to 2.31, but kinetic FID rises from 21.78 to 23.58. Keeping the decoder fixed, we let the prior determine the timing and reach of each gesture directly in the shared space. R@3 rises to 73.63\% and kinetic FID falls to 3.07. In the jumping jack in Fig.~\ref{fig:qual}, G1 spreads its feet farther apart and raises both hands higher with MooM.

\input{tables/paper_T3_text.tex}
\paragraph{Kinetic fidelity and smoothness.}
Smooth motion can still span a narrow range of speeds. On 128 matched clips, decoding GENMO motion barely changes mean landmark speed at G1 scale (0.252 to 0.259\,m/s). MooM reaches 0.335\,m/s, closer to the reference (0.413\,m/s). With the decoder fixed, the mean term of kinetic FID falls from 6.45 to 1.11 on one draw of 4,640 motions. The larger gain comes from the covariance term (16.82 to 1.92), which captures how velocity and acceleration features vary together (supplement, Sec.~C).

\paragraph{Local pose and global placement.}
As in GENMO~\cite{iqbal2025genmo}, we test two or five keyframes. We use both endpoints in each case and add three evenly spaced interior poses for the five-keyframe test. Both methods receive human pose, shape and orientation at the selected times. MooM encodes each pose independently and estimates pelvis height from the lowest point on the soles.

We scale 18 human landmarks to G1 and fit a similarity transform to each pose separately (KF PA) or to all anchors in a clip jointly (KF WA). With two poses, MooM reduces KF PA from 80.83 to 24.47\,mm and KF WA from 246.26 to 176.46\,mm relative to GENMO with GMR (Table~\ref{tab:text_main}b). With five poses, the corresponding local error falls from 96.57 to 25.81\,mm. The placement gains persist when the alignment scale is fixed (supplement, Sec.~D). For the two-pose test, scoring against the reference motion decoded by the frozen G1 head gives 79.32\,mm for GENMO with GMR and 5.67\,mm for MooM.

Conditioning the shared pose code on keyframes avoids a separate fit that can shift the anchors. Midway through the squat in Fig.~\ref{fig:qual}, GENMO with GMR brings the hands toward the knees. MooM preserves the forward reach in both the generated and executed poses.

\paragraph{Role of text under pose constraints.}
With two poses, adding text changes KF PA by less than 0.1\,mm but reduces KF WA from 287.36 to 176.46\,mm and raises R@3 from 24.85\% to 74.66\%. The endpoints constrain articulation, while language helps determine the action and how far the robot moves. G1 completes 117 clips with text and 123 without.

Five poses reveal more of the action. Even when the caption is withheld, R@3 against that caption rises from 24.85\% to 53.69\%. Language still improves the placement of the five poses, reducing KF WA from 250.37 to 216.87\,mm. With text, jitter near mask transitions (Seam) increases from 12.79 to 27.30 as we move from two to five poses. Each interior pose constrains both the approach and the departure, whereas an endpoint constrains only one side.

\subsection{Sharing computation across robots}
\label{sec:exp_multi_eff}
\input{tables/paper_T4_multi.tex}
\paragraph{Accuracy across morphologies.}
For the same angular error, a longer arm produces a larger displacement at the hand. On each of the five robots evaluated with GMR, MooM achieves lower video and SMPL pose errors than the corresponding GMR pipelines (Table~\ref{tab:multi_robot}). The video gain over GVHMR with GMR ranges from 4.18\,mm on T1 to 16.44\,mm on H1. With each decoder fixed, the MooM prior lowers kinetic FID relative to GENMO on all eight original robots, from 23.60 to 3.77 on average.

To add Fourier N1, we froze MooM and trained a new 0.61M-parameter decoder on cached SMPL codes in 10.5 minutes on one RTX~3090. This decoder achieves 39.35\,mm video PA versus 50.20\,mm for GVHMR with GMR. Through the shared representation, a single lightweight decoder thus transfers from motion capture to video, text and keyframes without further training (supplement, Sec.~E).

\paragraph{Cost of additional robots.}
On a single RTX~3090, MooM generates 193 frames of motion from text for eight humanoids in 2.36\,s with 50 DDIM steps. Reusing the same sample adds only 0.04\,s over G1 alone. For a 1,000-frame video, expanding from one to eight robots adds 0.14\,s (supplement, Sec.~C).

\input{tables/paper_T5_ablations.tex}
\subsection{Alignment and motion continuity}
\label{sec:exp_ablation}
\paragraph{Stage 1 alignment ablation.}
We retrieve paired observations among 256 candidates in both directions and average across three validation sources (Table~\ref{tab:ablations}). Top-1 retrieval rises from 60.61\% without alignment to 75.91\% with symmetric and 76.17\% with asymmetric alignment. At similar retrieval accuracy, one-way alignment retains more feature directions, raising effective rank from 17.25 to 18.75. It also yields the lowest SMPL error (31.95\,mm) at the selected checkpoints.

\paragraph{Cross-modal continuation.}
On 24 video-to-text transitions, directly joining the clips produces a mean pose jump of 113.18\,mm. Resampling 36 frames with three observed poses reduces the jump to 15.41\,mm. With the same sampling budget, conditioning on the full 16-frame prefix reduces it to 14.16\,mm. The clearest benefit of the prefix is in world coordinates. With the incoming velocities available, displacement at the join falls from 97.31 to 76.36\,mm relative to sparse poses. G1 completes 16 sequences with direct joining, 18 with sparse poses and 19 with the prefix (supplement, Sec.~D).

%% file: tables/paper_T1_geometry.tex
\begin{table*}[t]
\centering\small\renewcommand{\arraystretch}{1.08}
\caption{\textbf{Reconstruction accuracy on G1.} Video pipelines share camera motion. Ground-truth SMPL isolates retargeting. Distances are in mm, angles in degrees and rates in percent. Bold marks the best result. We underline second place in groups of at least three comparable methods.}\label{tab:geometry}
\PaperPanel{(a) Monocular video}
\begingroup\setlength{\tabcolsep}{1.4pt}
\PaperGrid{lrrrrrrrrrrr}{
\toprule
 & \multicolumn{6}{c}{EMDB-2} & \multicolumn{2}{c}{EMDB-1} & \multicolumn{3}{c}{3DPW} \\
\cmidrule(lr){2-7}\cmidrule(lr){8-9}\cmidrule(lr){10-12}
Method & WA$_{100}$$\downarrow$ & W$_{100}$$\downarrow$ & RTE$\downarrow$ & PA$\downarrow$ & Jitter$\downarrow$ & FS$\downarrow$ & PA$\downarrow$ & Local$\downarrow$ & PA$\downarrow$ & Local$\downarrow$ & Accel$\downarrow$ \\
\midrule
GVHMR$\to$GMR & 124.31 & 249.50 & 2.24 & 49.79 & \underline{41.72} & \textbf{7.59} & 52.78 & 75.28 & 56.35 & 83.23 & \underline{5.48} \\
GENMO$\to$GMR & 121.18 & 246.58 & 2.14 & 51.31 & 44.10 & \underline{8.42} & 52.96 & 76.65 & 56.30 & 84.30 & 5.55 \\
MooM (unfiltered) & \underline{97.77} & \underline{229.20} & \textbf{1.35} & \underline{39.58} & 104.84 & 16.16 & \underline{48.06} & \underline{70.84} & \underline{48.88} & \underline{76.62} & 5.98 \\
\rowcolor{MooMTint} MooM & \textbf{95.54} & \textbf{227.08} & \textbf{1.35} & \textbf{39.36} & \textbf{7.82} & 8.79 & \textbf{47.90} & \textbf{70.60} & \textbf{48.66} & \textbf{76.39} & \textbf{4.51} \\
\bottomrule
}
\endgroup
\PaperPanel{(b) Ground-truth SMPL on EMDB-2}
\begingroup\setlength{\tabcolsep}{1.4pt}
\PaperGrid{lrrrrrrrrr}{
\toprule

Method & PA$\downarrow$ & RTE$\downarrow$ & TDE$\downarrow$ & EDE$\downarrow$ & Fr\'echet$\downarrow$ & Fail$_{65}$$\downarrow$ & Jitter$\downarrow$ & FS$\downarrow$ & Limits$\downarrow$ \\
\midrule
GMR & \underline{39.21} & \textbf{2.16} & \underline{5.43} & 15.30 & \underline{173.79} & 0.50 & 18.59 & \underline{3.25} & \textbf{0.00} \\
UMR & 46.31 & 4.50 & 7.04 & \underline{15.00} & 186.37 & \textbf{0.00} & \underline{15.23} & 4.08 & \underline{0.13} \\
OmniRetarget & 43.70 & 3.69 & 7.18 & 18.94 & 201.80 & 6.47 & 29.42 & \textbf{1.18} & 1.21 \\
\rowcolor{MooMTint} MooM & \textbf{23.42} & \underline{3.45} & \textbf{1.97} & \textbf{5.30} & \textbf{162.92} & \textbf{0.00} & \textbf{14.87} & 3.66 & 0.38 \\
\bottomrule
}
\endgroup
\par\smallskip{\footnotesize\raggedright Unfiltered omits temporal smoothing. GVHMR, GENMO and the MooM video backbone used the 3DPW training split. On public reconstruction sets, GMR starts at the pelvis target of the first input frame.\par}
\end{table*}

%% file: tables/paper_T2_tracking.tex
\begin{table*}[t]
\centering\small\renewcommand{\arraystretch}{1.08}
\caption{\textbf{Tracking observed motion on MotionPRO.} We compare G1 references and simulated motions to the same human target on 362 clips. Distances are in mm. SR gives the completion count (percentage).}\label{tab:tracking}
\begingroup\setlength{\tabcolsep}{1.4pt}
\PaperGrid{llrrrr}{
\toprule
\multicolumn{2}{c}{} & \multicolumn{2}{c}{G1 reference} & \multicolumn{2}{c}{Simulated execution} \\
\cmidrule(lr){3-4}\cmidrule(lr){5-6}
Input & Method & PA$\downarrow$ & Jitter$\downarrow$ & SR$\uparrow$ & Exec. PA$\downarrow$ \\
\midrule
RGB & GVHMR$\to$GMR & 39.46 & 7.94 & 313 (86.46\%) & 41.77 \\
 & GVHMR$\to$NMR & 39.19 & 1.63 & 340 (93.92\%) & 43.32 \\
 & WHAM$\to$GMR & 45.88 & 63.26 & 295 (81.49\%) & 42.89 \\
 & WHAM$\to$NMR & 43.15 & 4.87 & 342 (94.48\%) & 46.56 \\
 & BeyondRetarget (in-domain) & 26.36 & 1.41 & 347 (95.86\%) & 35.04 \\
\rowcolor{MooMTint}  & MooM & 34.54 & 4.74 & 342 (94.48\%) & 39.01 \\
\midrule
SMPL & GMR & 32.02 & 10.65 & 347 (95.86\%) & 35.93 \\
 & NMR & 33.26 & 1.71 & 346 (95.58\%) & 40.32 \\
\rowcolor{MooMTint}  & MooM & 18.46 & 3.47 & 344 (95.03\%) & 28.05 \\
 & MooM (+Contact) & 18.68 & 3.48 & 349 (96.41\%) & 28.80 \\
\bottomrule
}
\endgroup
\par\smallskip{\footnotesize\raggedright Baselines are from BeyondRetarget~\cite{beyondretarget}, Table~1. PA and Exec.\ PA denote its MAMPJPE and executed MAMPJPE. MooM uses SONIC v1.1. Controller versions may differ across studies. +Contact refines foot support on level ground.\par}
\end{table*}

%% file: tables/paper_T3_text.tex
\begin{table*}[t]
\centering\small\renewcommand{\arraystretch}{1.08}
\caption{\textbf{Generating G1 motion on HumanML3D.} We evaluate 4,640 items per run and track 128 distinct motions. KF PA, KF WA and PA-Track are in mm, Jitter and Seam in $10\,\mathrm{m/s^3}$, and R@3 and SR in percent.}\label{tab:text_main}
\PaperPanel{(a) Text-to-motion generation}
\begingroup\setlength{\tabcolsep}{1.4pt}
\PaperGrid{lrrrrrrrr}{
\toprule

Method & R@3$\uparrow$ & FID$\downarrow$ & MMod.$\uparrow$ & FID$_k$$\downarrow$ & PFC$\downarrow$ & Jitter$\downarrow$ & SR$\uparrow$ & PA-Track$\downarrow$ \\
\midrule
SMPL$\to$MooM (oracle) & 76.38 & 0.677 & -- & 0.35 & 0.199 & 5.97 & -- & -- \\
\midrule
GENMO$\to$GMR & 60.12 & 5.860 & \underline{3.109} & \underline{21.78} & \textbf{0.183} & 17.74 & 87.50 & 29.62 \\
GENMO$\to$MooM & \underline{66.63} & \underline{2.325} & \textbf{3.119} & 23.58 & \underline{0.377} & \textbf{2.31} & \underline{89.06} & \underline{24.02} \\
\rowcolor{MooMTint} MooM & \textbf{73.63} & \textbf{1.359} & 2.771 & \textbf{3.07} & 0.506 & \underline{4.48} & \textbf{91.41} & \textbf{21.43} \\
\bottomrule
}
\endgroup
\PaperPanel{(b) Keyframe-conditioned generation}
\begingroup\setlength{\tabcolsep}{1.4pt}
\PaperGrid{lrrrrrrrrrr}{
\toprule
& \multicolumn{5}{c}{Two keyframes} & \multicolumn{5}{c}{Five keyframes} \\
\cmidrule(lr){2-6}\cmidrule(lr){7-11}
Method & KF PA$\downarrow$ & KF WA$\downarrow$ & R@3$\uparrow$ & Seam$\downarrow$ & SR$\uparrow$ & KF PA$\downarrow$ & KF WA$\downarrow$ & R@3$\uparrow$ & Seam$\downarrow$ & SR$\uparrow$ \\
\midrule
GENMO$\to$GMR & 80.83 & \underline{246.26} & \underline{61.40} & 30.12 & 88.28 & 96.57 & 305.91 & \underline{63.79} & 30.62 & 87.50 \\
MooM (no text) & \underline{24.48} & 287.36 & 24.85 & \textbf{11.06} & \textbf{96.09} & \underline{25.82} & \underline{250.37} & 53.69 & \textbf{23.60} & \textbf{94.53} \\
\rowcolor{MooMTint} MooM & \textbf{24.47} & \textbf{176.46} & \textbf{74.66} & \underline{12.79} & \underline{91.41} & \textbf{25.81} & \textbf{216.87} & \textbf{74.01} & \underline{27.30} & \underline{90.63} \\
\bottomrule
}
\endgroup
\par\smallskip{\footnotesize\raggedright The GENMO pipelines in (a) share human samples. The oracle is unranked. In (b), we use human landmarks scaled to G1. In both tasks, GMR starts at the scaled pelvis pose of the first GENMO frame.\par}
\end{table*}

%% file: tables/paper_T4_multi.tex
\begin{table*}[t]
\centering\small\renewcommand{\arraystretch}{1.08}
\caption{\textbf{Motion quality across robot morphologies.} We report PA (mm) on EMDB-2 and kinetic FID on HumanML3D. Lower is better. The mean covers the eight original robots. We trained the N1 decoder separately on SMPL alone.}\label{tab:multi_robot}
\begingroup\setlength{\tabcolsep}{1.4pt}
\PaperGrid{llrrrrrrrrrr}{
\toprule
 & & \multicolumn{9}{c}{Original eight robots} & Adapted \\
\cmidrule(lr){3-11}\cmidrule(lr){12-12}
Metric & Method & G1 & H1 & T1 & Tienkung & R1 & GR1-T1 & GR2-V3 & Atlas & Mean & N1 \\
\midrule
RGB PA & GVHMR$\to$GMR & \underline{49.79} & \underline{86.43} & \underline{69.20} & \underline{101.21} & \multicolumn{4}{c}{--} & -- & \underline{50.20} \\
 & GENMO$\to$GMR & 51.31 & 89.52 & 70.46 & 101.61 & \multicolumn{4}{c}{--} & -- & 50.64 \\
\rowcolor{MooMTint}  & MooM & \textbf{39.36} & \textbf{69.99} & \textbf{65.02} & \textbf{95.15} & 39.81 & 48.56 & 50.61 & 85.74 & 61.78 & \textbf{39.35} \\
\midrule
SMPL PA & GMR & 39.21 & 93.10 & 67.24 & 101.71 & \multicolumn{4}{c}{--} & -- & 36.50 \\
\rowcolor{MooMTint}  & MooM & \textbf{23.42} & \textbf{49.61} & \textbf{56.12} & \textbf{83.93} & 30.24 & 32.33 & 33.86 & 59.62 & 46.14 & \textbf{26.32} \\
\midrule
Text FID$_k$ & GENMO$\to$MooM & 23.58 & 24.38 & 25.71 & 20.63 & 22.22 & 23.58 & 22.11 & 26.57 & 23.60 & 23.26 \\
\rowcolor{MooMTint}  & MooM & \textbf{3.07} & \textbf{4.15} & \textbf{6.26} & \textbf{2.66} & \textbf{2.40} & \textbf{3.09} & \textbf{2.69} & \textbf{5.87} & \textbf{3.77} & \textbf{2.71} \\
\bottomrule
}
\endgroup

\end{table*}

%% file: tables/paper_T5_ablations.tex
\begin{table}[t]
\centering\small\renewcommand{\arraystretch}{1.08}
\caption{\textbf{Effect of alignment.} We average G1 pelvis-relative errors (mm), Top-1 retrieval (\%) and effective rank over three validation sources.}\label{tab:ablations}
\begingroup\setlength{\tabcolsep}{1.4pt}
\PaperGrid{lrrrr}{
\toprule

Alignment & RGB$\downarrow$ & SMPL$\downarrow$ & Top-1$\uparrow$ & Eff. rank \\
\midrule
None & 51.29 & \underline{32.24} & 60.61 & 19.77 \\
Symmetric & \textbf{51.02} & 32.45 & \underline{75.91} & 17.25 \\
\rowcolor{MooMTint} Asymmetric & \underline{51.17} & \textbf{31.95} & \textbf{76.17} & 18.75 \\
\bottomrule
}
\endgroup

\end{table}

%% file: sec/5_conclusion.tex
\newpage
\section{Conclusion and limitations}
\label{sec:conclusion}
MooM unifies motion recovery and conditional generation in a space shaped by the kinematics of multiple humanoids. Asymmetric stop-gradient alignment brings video and motion capture into this space, where a heading-local diffusion prior learns to synthesize motion from text, satisfy sparse keyframes, and continue observed performances. By decoding joint trajectories directly, MooM avoids a separate retargeting step for each robot and improves pose accuracy, keyframe adherence, and kinetic fidelity over pipelines that first produce human motion. Sharing the representation lets multiple robots reuse a single reconstruction or sample at low marginal cost. It also enabled us to extend all four modalities to Fourier N1 by training only a lightweight decoder on motion capture.

\paragraph{Limitations.}
Global root motion from video depends on external camera estimates, so camera drift can distort height. The diffusion prior processes a window of specified duration with noncausal attention. Streaming control would require causal generation. We evaluate closed-loop tracking on a simulated G1 on level ground. Extending these tests to other bodies, varied terrain, and physical robots remains open.

%% file: supplement.tex
\clearpage
\setlength{\textwidth}{\dimexpr\paperwidth-1.6in\relax}
\setlength{\textheight}{\dimexpr\paperheight-1.6in\relax}
\setlength{\oddsidemargin}{-0.2in}
\setlength{\evensidemargin}{-0.2in}
\setlength{\topmargin}{-0.2in}
\setlength{\headheight}{0pt}
\setlength{\headsep}{0pt}
\setlength{\footskip}{30pt}
\onecolumn
\pagestyle{plain}
\setcounter{page}{1}
\setlength{\parindent}{0pt}
\newcommand{\SupHeading}[1]{\par\addvspace{9pt}{\large\bfseries #1}\par\nobreak\smallskip}

\renewcommand{\thepage}{S\arabic{page}}
\makeatletter
\renewcommand\paragraph{\@startsection{paragraph}{4}{\z@}{7pt plus 1pt minus 1pt}{-.7em}{\normalfont\normalsize\bfseries}}
\makeatother

\begin{center}
{\MooMName}\\[3pt]
{\large Supplementary Material}\\[3pt]
{\normalsize Tianyu Xiong\qquad Yi Lu\qquad Qiu Shen\qquad Xun Cao}
\end{center}
\normalsize
\input{sec/X_suppl}

%% file: sec/X_suppl.tex
\small\SupHeading{A. Model and evaluation protocols}
\paragraph{Observation model.}
We read SMPL pose and shape from \texttt{bedlam\_vid.npz} and \texttt{h36m\_train.npz} in the TRAM data layout. Video windows span 16 frames with stride 16 during training and 1 at inference. The adapter combines visual features (1,024), motion features (384) and 148 estimated SMPL parameters (23 local rotations in 6D and 10 shape coefficients). A frame projection and two temporal residual blocks map the concatenation to a 256-dimensional pose code. The SMPL encoder combines 148 pose and shape features with 69 pelvis-relative joint coordinates. The temporal convolutions have width 3 and dilations 1 and 2. Each head predicts $\hat{\mathbf q}_t^{(k)}=\Delta\mathbf q_t^{(k)}+\mu^{(k)}$, with learned residual $\Delta\mathbf q_t^{(k)}$ and fixed nominal angles $\mu^{(k)}=\mathbf 0$. The G1, R1, GR1-T1, GR2-V3, H1, T1 Serial, Tienkung and Atlas V4 models have 29, 26, 32, 29, 21, 23, 20 and 30 actuated coordinates, respectively. For accuracy evaluation, R1, T1 Serial and Atlas V4 include ankle calibration under single-foot support.

\paragraph{Losses and reference frames.}
We align the pelvis, torso, and bilateral hip, knee, ankle, foot, shoulder, elbow, wrist and hand landmarks. We use fixed segment scale factors and a torso proxy defined by the target geometry. The T1 Serial foot targets use forefoot points on the sole plane. We apply position supervision to the 17 non-pelvis landmarks. The weights for local position, local orientation, landmark velocity, landmark acceleration, normalized joint acceleration and joint limits are $1,0.25,0.10,0.025,0.01,1$. We normalize position, velocity and acceleration residuals with scales of $0.05L$, $0.5L/\mathrm{s}$ and $5L/\mathrm{s}^2$, where $L$ is the robot's leg length. We apply a Huber penalty to their norms. Joint acceleration uses coordinates normalized by the joint ranges. We square the amount by which angles exceed their limits after scaling by $3^\circ$. The three derivative terms ramp up linearly over five epochs. The alignment penalty uses a smooth-$L_1$ transition at 1, with $\lambda=0.1$.

\paragraph{Motion prior.}
The denoiser has eight Transformer blocks of width 512 with eight attention heads. It contains 52.50M trainable parameters and 23.04M frozen positional parameters. These counts exclude the fixed T5 text encoder and the observation model. With channels numbered from 1, mask bit 1 selects pose (1--256), bit 2 selects height (259) and tilt (261--266), and bit 3 selects planar velocity (257--258) and yaw increment (260). The conditioning network concatenates the masked values with the three bits, then applies a $269\!\to\!256\!\to\!512$ network with a SiLU activation and a zero-initialized, bias-free output layer. Its input has 269 channels, while the diffusion state retains 266.

\paragraph{Conditioning and optimization.}
After 70,000 text updates we train on mixed conditions for 25,000 updates, then refine for 18,000. In the first mixed phase, the fusion layer receives clean conditions but the denoiser input stays noisy. We weight known channels by 0.05, omit the boundary loss and include interior poses in every sparse example. Peak learning rates are $2\times10^{-5}$ for the backbone and $10^{-4}$ for fusion. The final phase uses Eqs.~(6)--(7), halves both rates and mixes text only (50\%), sparse poses (25\%), continuous endpoints (15\%) and local velocities (10\%). Of the sparse examples, 27.5\% use endpoints alone and the rest add one to five interior poses. Caption dropout is 0.5 for sparse poses and 0.1 otherwise. We use AdamW with batch size 16, a 300-step warm-up and cosine decay in the final phase. We sample the exponential moving average with 50 deterministic DDIM steps and guidance scale 2.5.

\paragraph{Temporal supervision.}
The 1,000-step cosine schedule starts at zero. Below step 250 we apply the path loss. Below step 500 we compare first and second temporal differences within three frames of each mask switch using smooth-$L_1$ with threshold 0.1 in standardized space. We sum the pose and root means, weighting first and second differences by 0.12 and 0.05. Known channels retain full reconstruction weight in the final phase.

\paragraph{Baseline interfaces.}
GENMO uses the released GEM-SMPL model. For public reconstruction we combine camera-frame poses with shared camera motion. GMR uses a neutral SMPL-X body with template stature, the pelvis and 21 body rotations. For both reconstruction and generation, we initialize the floating base with the scaled target pelvis position and orientation from the first input frame. Using the default start instead gives 56.34\,mm PA for GVHMR and 60.86\,mm for GENMO on EMDB-2. UMR uses a fixed body shape and global foot alignment. OmniRetarget uses the first 22 world joints in the robot-only mode of Holosoma.

\paragraph{Video and contact.}
Three EMDB-2 sequences overlap with EMDB-1, used for validation by the frozen visual backbone. Excluding them gives 38.37\,mm PA for MooM, 49.69\,mm for GVHMR with GMR and 51.21\,mm for GENMO with GMR. We apply the WHAM mask to all 37 test tracks on 3DPW. Video smoothing uses a cubic Savitzky--Golay filter with windows of 21 frames for translation and rotation and 17 for joint angles. The SMPL contact variant on MotionPRO adjusts root height and leg kinematics for support. On MotionPRO we measure sliding during pressure-labeled support with a reference speed at most 1\,m/s for at least four frames. On EMDB both reference sole vertices must move less than 1\,cm per frame.

\paragraph{Tracking and terrain.}
We track clips of about 600 source frames at 50\,Hz on MotionPRO. After 0.5\,s, three consecutive violations end a rollout. Thresholds are 1\,rad for root orientation and 0.25\,m for height at the root, wrists, or ankles. Errors are averaged over all executed frames, including failure prefixes. For the video example in Fig.~3, we apply a constant vertical shift where needed to give the lowest tracked point at least 3\,cm of clearance. Each row compares matched instants. The keyframe example also uses the caption.

\clearpage
\SupHeading{B. Extended evaluations}
\paragraph{Generation metrics.}
For all methods we retain 16 of the 18 landmarks, omitting the two hand tips. We resample the remaining points from 30 to 20\,Hz, then scale a neutral template by torso length and shoulder width in the torso frame to add two spine joints, both clavicles, the neck and the head. R@k measures how often a caption retrieves its motion among the top $k$ of 32 candidates. MM-Dist measures paired embedding distance. Diversity measures variation across samples. MModality averages all ten pairwise distances among five draws for each of 80 fixed prompts and durations. We use 4,000 bootstrap draws over 78 distinct prompt clusters for its 95\% interval and omit the deterministic oracle. Other intervals here are 95\% Student-$t$ half-widths over five runs of 4,640 clips. Retrieval is in percent. For Diversity, closeness to 9.44 is preferable.

Among checkpoints saved every 5,000 updates and at the end of the final phase, the last minimizes the mean of text and five-anchor losses on 24 validation clips. A subsequent comparison on 128 test items covers 127 sources after merging mirrors. Offline scores include them. Tracking uses the first 128 distinct remaining sources in the original shuffle. Excluding the 127 sources and keeping 4,320 items in complete batches gives R@3 of 59.99\% for GENMO with GMR, 66.56\% for GENMO with MooM and 73.68\% for MooM.

\PaperPanel{Retrieval and distribution on HumanML3D}
\par\smallskip\begingroup\setlength{\tabcolsep}{2pt}
\PaperGrid{lrrrrrr}{
\toprule
Method & R@1$\uparrow$ & R@2$\uparrow$ & R@3$\uparrow$ & FID$\downarrow$ & MM-Dist$\downarrow$ & Div. \\
\midrule
SMPL$\to$MooM (oracle) & 47.15 $\pm$ 0.82 & 66.46 $\pm$ 0.91 & 76.38 $\pm$ 1.03 & 0.677 $\pm$ 0.007 & 3.211 $\pm$ 0.031 & 9.146 $\pm$ 0.197 \\
\midrule
GENMO$\to$GMR & 31.44 $\pm$ 0.23 & 48.94 $\pm$ 0.79 & 60.12 $\pm$ 0.51 & 5.860 $\pm$ 0.130 & 4.484 $\pm$ 0.029 & 7.993 $\pm$ 0.241 \\
GENMO$\to$MooM & 36.26 $\pm$ 0.33 & 55.01 $\pm$ 0.54 & 66.63 $\pm$ 0.42 & 2.325 $\pm$ 0.045 & 3.937 $\pm$ 0.020 & 8.957 $\pm$ 0.290 \\
\rowcolor{MooMTint} MooM & \textbf{42.56 $\pm$ 0.22} & \textbf{62.21 $\pm$ 0.77} & \textbf{73.63 $\pm$ 0.96} & \textbf{1.359 $\pm$ 0.049} & \textbf{3.444 $\pm$ 0.017} & \textbf{9.479 $\pm$ 0.328} \\
\bottomrule
}
\endgroup
\par\addvspace{8pt}\PaperPanel{Diversity and physical quality on G1}
\begingroup\setlength{\tabcolsep}{2pt}
\PaperGrid{lrrrrr}{
\toprule
Method & MModality$\uparrow$ & FID$_k\downarrow$ & PFC$\downarrow$ & Jitter$\downarrow$ & Limits$\downarrow$ \\
\midrule
SMPL$\to$MooM (oracle) & -- & 0.353 $\pm$ 0.002 & 0.199 $\pm$ 0.001 & 5.969 $\pm$ 0.003 & 0.5370 $\pm$ 0.0004 \\
\midrule
GENMO$\to$GMR & 3.109 [2.840, 3.393] & 21.777 $\pm$ 0.833 & \textbf{0.183 $\pm$ 0.005} & 17.736 $\pm$ 0.394 & $\mathbf{<0.01}$ \\
GENMO$\to$MooM & \textbf{3.119 [2.811, 3.455]} & 23.583 $\pm$ 0.919 & 0.377 $\pm$ 0.012 & \textbf{2.311 $\pm$ 0.020} & 0.827 $\pm$ 0.013 \\
\rowcolor{MooMTint} MooM & 2.771 [2.506, 3.047] & \textbf{3.072 $\pm$ 0.110} & 0.506 $\pm$ 0.078 & 4.484 $\pm$ 0.203 & 0.600 $\pm$ 0.009 \\
\bottomrule
}
\endgroup
\FloatBarrier\par\addvspace{9pt}\noindent\begin{minipage}{\linewidth}
\PaperPanel{Jitter across bodies}
\par\smallskip\begingroup\setlength{\tabcolsep}{2pt}
\PaperGrid{lrrrrrrrrr}{
\toprule
Method & G1$\downarrow$ & R1$\downarrow$ & GR1-T1$\downarrow$ & GR2-V3$\downarrow$ & H1$\downarrow$ & T1$\downarrow$ & Tienkung$\downarrow$ & Atlas$\downarrow$ & Mean$\downarrow$ \\
\midrule
GENMO$\to$MooM & \textbf{2.31} & \textbf{2.17} & \textbf{2.64} & \textbf{3.00} & \textbf{3.36} & \textbf{2.13} & \textbf{3.07} & \textbf{3.44} & \textbf{2.766} \\
\rowcolor{MooMTint} MooM & 4.48 & 4.27 & 5.24 & 5.72 & 6.72 & 3.91 & 6.30 & 7.20 & 5.480 \\
\bottomrule
}
\endgroup
\smallskip The text panel of Table~4 reports kinetic FID. Here we give the corresponding five-seed mean jitter for the same eight robot decoders.
\end{minipage}\par
\FloatBarrier\par\addvspace{9pt}\noindent\begin{minipage}{\linewidth}
\PaperPanel{Alignment by validation source}
\begingroup\setlength{\tabcolsep}{2pt}
\PaperGrid{lrrrrrr}{
\toprule
Source / alignment & RGB Err.$\downarrow$ & SMPL Err.$\downarrow$ & Top-1 R$\to$S$\uparrow$ & Top-1 S$\to$R$\uparrow$ & Eff. Rank R$\uparrow$ & Eff. Rank S$\uparrow$ \\
\midrule
BEDLAM / None & 54.17 & 31.43 & 66.41 & 61.72 & \textbf{23.43} & \textbf{21.40} \\
BEDLAM / Symmetric & 54.39 & 31.67 & \textbf{78.91} & 80.47 & 18.92 & 19.03 \\
\rowcolor{MooMTint} BEDLAM / Asymmetric & \textbf{53.94} & \textbf{31.19} & 78.52 & \textbf{81.64} & 20.18 & 21.15 \\
\midrule
H36M / None & 36.94 & 30.35 & 45.31 & 58.59 & \textbf{18.92} & \textbf{19.08} \\
H36M / Symmetric & 37.35 & 30.58 & \textbf{57.81} & \textbf{73.83} & 16.80 & 17.44 \\
\rowcolor{MooMTint} H36M / Asymmetric & \textbf{36.34} & \textbf{30.04} & 57.42 & 73.05 & 18.16 & 18.94 \\
\midrule
3DPW-val / None & 62.76 & 34.95 & 66.80 & 64.84 & \textbf{18.26} & \textbf{17.52} \\
3DPW-val / Symmetric & \textbf{61.30} & 35.10 & 79.30 & 85.16 & 15.35 & 15.95 \\
\rowcolor{MooMTint} 3DPW-val / Asymmetric & 63.24 & \textbf{34.62} & \textbf{80.86} & \textbf{85.55} & 16.78 & 17.32 \\
\bottomrule
}
\endgroup
\end{minipage}\par
\paragraph{Alignment measures.}
The RGB and SMPL columns give pelvis-relative errors on G1 in mm. In each direction we retrieve the paired observation among 256 candidates. Effective rank is the exponential of the entropy of the normalized covariance eigenvalues. Table~5 averages both retrieval directions and both branch ranks. The three sources have equal weight. The 3DPW validation samples come from the training split. R denotes RGB and S denotes SMPL. The selected epochs for no, symmetric and asymmetric alignment are 50, 47 and 58. At the final epoch, retrieval retains the same ordering while pose errors change rank.
\clearpage
\SupHeading{C. Motion dynamics, embodiment and runtime}
\paragraph{Kinetic features.}
For each of 18 landmarks we compute mean squared horizontal speed, mean squared vertical speed and mean acceleration magnitude. We average derivatives over five frames, truncating at clip boundaries. Kinetic FID compares means and covariances of these 54 features standardized against the reference for each body. It uses robot landmarks directly.
\PaperPanel{World-space kinematics on 128 development clips}
We match clips, captions, seeds and durations. Values are means $\pm$ sample standard deviations across clips. First and second differences of 18 world landmarks at 30\,Hz give joint speed (m/s) and acceleration (m/s$^2$). Horizontal pelvis displacement gives root speed (m/s) and path length (m). Both G1-scale SMPL rows use the same segment and stature scaling.
\par\smallskip\begingroup\setlength{\tabcolsep}{2pt}
\PaperGrid{lrrrr}{
\toprule
Trajectory & Joint speed & Joint accel. & Root speed & Path length \\
\midrule
GT SMPL (native scale) & 0.526 $\pm$ 0.409 & 3.503 $\pm$ 3.151 & 0.356 $\pm$ 0.371 & 2.421 $\pm$ 2.600 \\
GT SMPL (G1 scale) & 0.413 $\pm$ 0.323 & 2.758 $\pm$ 2.467 & 0.272 $\pm$ 0.288 & 1.848 $\pm$ 1.993 \\
GT SMPL$\to$MooM & 0.407 $\pm$ 0.317 & 2.755 $\pm$ 2.386 & 0.272 $\pm$ 0.288 & 1.848 $\pm$ 1.993 \\
GENMO SMPL (native scale) & 0.300 $\pm$ 0.264 & 1.435 $\pm$ 1.134 & 0.222 $\pm$ 0.264 & 1.522 $\pm$ 2.090 \\
GENMO SMPL (G1 scale) & 0.252 $\pm$ 0.221 & 1.183 $\pm$ 0.925 & 0.189 $\pm$ 0.221 & 1.302 $\pm$ 1.739 \\
GENMO$\to$MooM & 0.259 $\pm$ 0.223 & 1.264 $\pm$ 0.999 & 0.189 $\pm$ 0.221 & 1.302 $\pm$ 1.739 \\
GENMO$\to$GMR & 0.283 $\pm$ 0.199 & 3.970 $\pm$ 3.310 & 0.199 $\pm$ 0.198 & 1.373 $\pm$ 1.607 \\
\rowcolor{MooMTint} MooM & 0.335 $\pm$ 0.315 & 2.240 $\pm$ 2.825 & 0.228 $\pm$ 0.300 & 1.503 $\pm$ 1.791 \\
\bottomrule
}
\endgroup

\PaperPanel{Kinetic FID on the full 4,640-clip test set}
The first two columns give the squared distance between feature means and the covariance term for one draw. The last column averages five seeds. We round terms independently.
\par\smallskip\begingroup\setlength{\tabcolsep}{2pt}
\PaperGrid{lrrrr}{
\toprule
Method & Mean term & Covariance term & Single-draw FID$_k$ & Five-seed mean FID$_k$ \\
\midrule
GENMO$\to$MooM & 6.450 & 16.818 & 23.268 & 23.583 \\
GENMO$\to$GMR & 3.280 & 18.140 & 21.420 & 21.777 \\
\rowcolor{MooMTint} MooM & 1.105 & 1.924 & 3.029 & 3.072 \\
\bottomrule
}
\endgroup
\paragraph{Interpreting the decomposition.}
Replacing GMR with the MooM decoder for GENMO motions increases the mean term by 3.17 and reduces the covariance term by 1.32. With the decoder fixed, moving from GENMO to MooM reduces the covariance term by 14.89. The largest change occurs upstream of the decoder, where the generator, training data and sampler vary together.

\PaperPanel{Agreement with each robot decoder at the specified poses}
On 128 development clips, each head decodes both the generated and reference poses. We report PA per anchor (mm). Table~3b uses scaled human landmarks on 4,640 motions.
\par\smallskip\begingroup\setlength{\tabcolsep}{2pt}
\PaperGrid{lrrrrrrrrr}{
\toprule
Keyframes & G1 & R1 & GR1-T1 & GR2-V3 & H1 & T1 & Tienkung & Atlas & Mean \\
\midrule
2 & 5.55 & 5.34 & 6.66 & 6.67 & 8.49 & 4.29 & 7.31 & 10.07 & 6.80 \\
5 & 7.11 & 6.49 & 8.54 & 8.60 & 10.77 & 5.52 & 9.16 & 12.38 & 8.57 \\
\bottomrule
}
\endgroup
\FloatBarrier\par\addvspace{9pt}\noindent\begin{minipage}{\linewidth}
\input{tables/paper_T6_eff.tex}
\PaperPanel{Text generation with ten DDIM steps}
\par\smallskip\begingroup\setlength{\tabcolsep}{2pt}
\PaperGrid{lrrrrrr}{
\toprule
Method & Single$\downarrow$ & G1 FPS$\uparrow$ & Fleet ($K$) & Fleet FPS$\uparrow$ & Per-Robot$\downarrow$ & VRAM$\downarrow$ \\
\midrule
GENMO$\to$GMR & 4.138 & 46.65 & 6.54 (4) & 29.50 & 1.636 & 2.02 \\
GENMO$\to$MooM & 2.117 & 91.18 & 2.17 (8) & 88.82 & 0.272 & 2.02 \\
\rowcolor{MooMTint} MooM & \textbf{2.037} & \textbf{94.75} & \textbf{2.09} (8) & \textbf{92.43} & \textbf{0.261} & \textbf{0.31} \\
\bottomrule
}
\endgroup
\smallskip We sum stage times in seconds for G1 and for $K$ robots. Per-robot time is the total divided by $K$. Peak and VRAM denote peak allocated GPU memory in GiB. Fleet FPS counts input frames. Text uses 193 frames and includes T5 encoding on CPU. Video includes preprocessing and export with camera motion supplied and excludes smoothing. Video and GENMO$\to$MooM use the original heads, and MooM text uses calibrated heads. Timing runs use the default GMR start.
\end{minipage}\par
\clearpage
\small\SupHeading{D. Conditioning, transitions and cost}
\paragraph{Matched keyframes.}
Two poses specify the endpoints. For five poses, we round five uniformly spaced frame indices to the nearest integers. Both methods draw one sample per item with 50 DDIM steps. GENMO conditions both guidance branches on 148 channels encoding pose, shape and orientation at these times. GMR converts the generated motion to G1. At inference, MooM encodes each SMPL pose independently with a one-frame input and replicate padding. It sets the lowest sole point of that pose at ground level and scales the resulting pelvis height to G1. Pose, height and tilt are known at the specified times. Planar velocity and yaw increments remain free. For scoring, we rescale the source SMPL segments to G1 and place the landmarks along the scaled source pelvis trajectory.

\paragraph{Anchor and boundary errors.}
KF PA fits a similarity transform to 18 landmarks at each pose. KF WA fits one similarity transform across all poses in a clip. We also fix the scale to one, as in video WA$_{100}$. The rigid fit below uses the same scaled human targets as Table~3b. For the alternative local score we decode the reference through the frozen G1 head. Both tests use 4,640 clips and report mm. Passing GENMO outputs through the MooM decoder gives local errors of 65.10 and 80.28\,mm against the decoded target. Seam measures mean world-space landmark jerk within three frames of each mask switch in Jitter units. Retrieval without text uses the withheld caption.
\par\smallskip\begingroup\setlength{\tabcolsep}{2pt}
\PaperGrid{lrrrr}{
\toprule
 & \multicolumn{2}{c}{KF WA, fixed scale} & \multicolumn{2}{c}{KF PA, decoded target} \\
\cmidrule(lr){2-3}\cmidrule(lr){4-5}
Method & Two poses & Five poses & Two poses & Five poses \\
\midrule
GENMO$\to$GMR & 370.00 & 358.53 & 79.32 & 94.42 \\
MooM (no text) & 414.13 & 289.95 & 5.84 & 7.41 \\
\rowcolor{MooMTint}MooM & \textbf{317.14} & \textbf{266.64} & \textbf{5.67} & \textbf{7.32} \\
\bottomrule}
\endgroup

\medskip\PaperPanel{Distribution and tracking under pose constraints}
GENMO reports minimum human error over ten candidates. Here each G1 motion is scored directly. FID and FID$_k$ use all 4,640 clips. PA-Track (mm) compares the simulated pose with its own reference on 128 motions disjoint from the checkpoint comparison.
\par\smallskip\input{tables/supp_keyframes.tex}\par\smallskip On these 128 clips, KF PA for two and five poses is 78.49 and 95.39\,mm for GENMO with GMR and 24.33 and 26.19\,mm for MooM, using the scaled human landmarks of Table~3b.
\medskip\PaperPanel{Transitions from observed video to generated motion}
Both transitions resample 36 frames with 25 DDIM steps on 24 EMDB-2 and text pairs, holding the remaining tail fixed. We condition on three poses or all 16 preceding frames. Jitter is in $10\,\mathrm{m/s^3}$ and distances in mm. Counts indicate reaching the join, continuing for at least 0.25\,s and completing the sequence.
\par\smallskip\begingroup\setlength{\tabcolsep}{2pt}
\PaperGrid{lrrrrrrr}{
\toprule
Method & Entry jitter & PA jump & World disp. & Exit jitter & Reached & Cleared & Completed \\
\midrule
Direct splice & 359.95 & 113.18 & 228.49 & 4.84 & 18 & 17 & 16 \\
Sparse anchors & 148.32 & 15.41 & 97.31 & 37.00 & 20 & 18 & 18 \\
Prefix transition & 113.01 & 14.16 & 76.36 & 34.05 & 20 & 19 & 19 \\
\bottomrule
}
\endgroup\par\smallskip Both resampling strategies lower entry jitter but increase jitter where the resampled motion meets the fixed tail.
\par\medskip
\noindent\begin{minipage}{\linewidth}
\centering
\includegraphics[width=.86\linewidth]{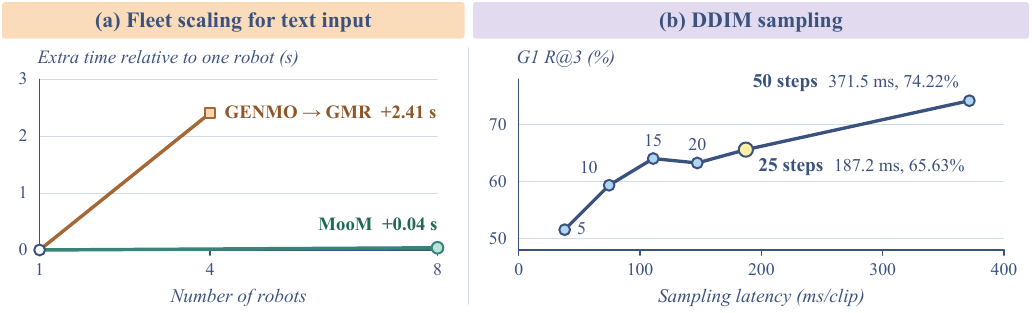}
\par\smallskip\raggedright
\textbf{Figure S1. Sharing generation and varying the sampling budget.} Left, additional stage time relative to a single G1 output, calculated before rounding. Lines connect measured endpoints. Right, sampling latency and retrieval on 128 fixed prompts. Each point is a separate DDIM step count. Reducing the step count from 50 to 25 cuts sampling time from 371.5 to 187.2\,ms and lowers R@3 from 74.22\% to 65.63\%.
\end{minipage}\par
\input{sec/E_transfer}

%% file: tables/paper_T6_eff.tex
\PaperPanel{Runtime on one RTX 3090}
\begingroup\setlength{\tabcolsep}{2pt}
\PaperGrid{llrrrrr}{
\toprule
Input & Method & G1 & $K$ & Total & Per robot & Peak \\
\midrule
Video, 1,000 frames & GVHMR$\to$GMR & 87.72 & 4 & 110.10 & 27.53 & 5.55 \\
\rowcolor{MooMTint} & MooM & 186.17 & 8 & 186.31 & 23.29 & 3.28 \\
\midrule
Text, 50 steps & GENMO$\to$GMR & 5.57 & 4 & 7.97 & 1.99 & 2.07 \\
 & GENMO$\to$MooM & 3.53 & 8 & 3.60 & 0.45 & 2.07 \\
\rowcolor{MooMTint} & MooM & 2.32 & 8 & 2.36 & 0.30 & 0.31 \\
\bottomrule}
\endgroup
\par\smallskip

%% file: tables/supp_keyframes.tex
\begingroup\setlength{\tabcolsep}{1.4pt}
\PaperGrid{lrrrrrr}{
\toprule
 & \multicolumn{3}{c}{Two keyframes} & \multicolumn{3}{c}{Five keyframes} \\
\cmidrule(lr){2-4}\cmidrule(lr){5-7}
Method & FID$\downarrow$ & FID$_k$$\downarrow$ & PA-Track$\downarrow$ & FID$\downarrow$ & FID$_k$$\downarrow$ & PA-Track$\downarrow$ \\
\midrule
GENMO$\to$GMR & 5.143 & 19.94 & 29.42 & 4.545 & 19.94 & 29.40 \\
MooM (no text) & 4.244 & 23.14 & \textbf{20.37} & 3.089 & 17.20 & \textbf{22.05} \\
\rowcolor{MooMTint} MooM & \textbf{1.181} & \textbf{2.46} & 22.02 & \textbf{1.347} & \textbf{3.07} & 22.71 \\
\bottomrule
}
\endgroup

%% file: sec/E_transfer.tex
\clearpage
\small\SupHeading{E. Adapting MooM to Fourier N1}

\paragraph{A new decoder trained only on motion capture.}
Neither training stage included N1. We freeze both encoders, all eight decoders and the diffusion prior. Only the new decoder learns from SMPL motion. Its 605,399 parameters map the 256-dimensional pose code through two 512-unit layers and a residual adapter of width 192 to 23 joint angles. N1 has six joints per leg, five per arm and a waist that rotates only in yaw. MooM and GMR use the same N1 model, joint limits and 18 landmarks. Foot landmarks lie on the soles 100\,mm ahead of the ankles. The neutral mesh stands 1.241\,m tall with the pelvis 0.699\,m above the ground.

\paragraph{Training cost.}
From each of BEDLAM and Human3.6M we sample 12,288 training and 512 validation windows of 16 frames each, split by recording. We cache codes for 393,216 training and 16,384 validation frames. The six losses and five-epoch ramp follow Sec.~A. AdamW uses batches of 256 windows, weight decay $10^{-4}$, gradient norm clipping at 0.5 and cosine decay from $2\times10^{-4}$ to $10^{-5}$. Validation loss (position plus 0.25 times orientation) is lowest at epoch 60 of 60. On one RTX~3090, training and validation take 630.56\,s with 0.69\,GiB peak allocated memory. Precomputing the codes adds 36.25\,s. We apply no ankle calibration or joint clipping.

\paragraph{Reconstruction on EMDB-2.}
We evaluate the 43,129 valid frames of 25 sequences using the metrics and units of Sec.~4.1. GMR starts at the first target pelvis pose. MooM uses direct decoding for SMPL and the video filter of Sec.~A for RGB. The video methods share camera motion. With no N1 video supervision, MooM lowers video PA on 24 of 25 sequences relative to GVHMR with GMR. On SMPL it lowers PA on all 25, with larger torso direction error on average.

\medskip
\begingroup\setlength{\tabcolsep}{2pt}\renewcommand{\arraystretch}{1.09}
\PaperGrid{lrrrrrrrrr}{
\toprule
SMPL & PA & TDE & EDE & Fr\'echet & Fail$_{65}$ & Jitter & Limits & RTE & FS \\
\midrule
GMR & 36.50 & \textbf{5.41} & 10.48 & \textbf{197.41} & 0.00 & 19.31 & \textbf{0.00} & \textbf{3.68} & \textbf{2.93} \\
\rowcolor{MooMTint}MooM & \textbf{26.32} & 8.41 & \textbf{6.13} & 205.78 & 0.00 & \textbf{14.01} & 0.62 & 4.22 & 3.44 \\
\bottomrule}
\smallskip
\PaperGrid{lrrrrrrr}{
\toprule
RGB video & PA & WA$_{100}$ & W$_{100}$ & RTE & Jitter & FS & Limits \\
\midrule
GVHMR$\to$GMR & \underline{50.20} & 179.82 & 353.67 & 3.62 & \underline{38.33} & \textbf{6.93} & \textbf{0.00} \\
GENMO$\to$GMR & 50.64 & \underline{174.72} & \underline{345.73} & \underline{3.50} & 40.46 & \underline{7.71} & \textbf{0.00} \\
\rowcolor{MooMTint}MooM & \textbf{39.35} & \textbf{95.21} & \textbf{237.41} & \textbf{1.35} & \textbf{7.75} & 9.02 & 0.19 \\
\bottomrule}
\endgroup

\paragraph{Generation on HumanML3D.}
Both generators use the same N1 decoder, prompts, durations and five seeds, with 4,640 motions per seed. We encode GENMO's SMPL output with the frozen SMPL encoder. MooM supplies pose codes directly. We restore root motion using N1's stature and neutral pelvis height. We report means and sample standard deviations across seeds. Limits reports violations in percent.

\smallskip
\begingroup\setlength{\tabcolsep}{2pt}\renewcommand{\arraystretch}{1.09}
\PaperGrid{lrrr}{
\toprule
Text & FID$_k$ & Jitter & Limits \\
\midrule
GENMO$\to$MooM & $23.26\pm0.78$ & $\mathbf{2.10}\pm0.02$ & $1.58\pm0.02$ \\
\rowcolor{MooMTint}MooM & $\mathbf{2.71}\pm0.08$ & $4.24\pm0.15$ & $\mathbf{0.95}\pm0.02$ \\
\bottomrule}
\endgroup

\paragraph{Independent keyframes.}
We condition on text and isolated poses (Sec.~D) and score against human landmarks scaled to N1. On all 4,640 clips, MooM achieves 29.58 and 31.75\,mm KF PA at two and five poses. Using the decoded reference instead gives 5.23 and 6.75\,mm. Below, we compare against both GMR starts on the same 128 held-out sources as in Sec.~B. All errors are in mm.

\smallskip
\begingroup\setlength{\tabcolsep}{2pt}\renewcommand{\arraystretch}{1.09}
\PaperGrid{lrrr}{
\toprule
KF PA on 128 clips & GENMO$\to$GMR (default) & GENMO$\to$GMR (pelvis start) & MooM \\
\midrule
Two poses & 77.55 & 77.98 & \textbf{29.10} \\
Five poses & 91.92 & 92.09 & \textbf{32.15} \\
\bottomrule}
\endgroup

\paragraph{Incremental inference time.}
We time cached codes on one Intel Xeon Silver 4314 thread, alternating the order of eight and nine decoders over 30 pairs after six warm-up pairs. We report median times in ms and the median of paired differences. Export includes root integration for text and reuses the G1 trajectory and root motion for video. Both write compressed files. We exclude encoding, camera estimation, diffusion and smoothing.

\smallskip
\begingroup\setlength{\tabcolsep}{2pt}\renewcommand{\arraystretch}{1.09}
\PaperGrid{lrrrrrr}{
\toprule
 & \multicolumn{3}{c}{Decoding only} & \multicolumn{3}{c}{Decoding and export} \\
\cmidrule(lr){2-4}\cmidrule(lr){5-7}
Input & Eight & Nine & Increment & Eight & Nine & Increment \\
\midrule
Text, 193 frames & 19.03 & 21.44 & $+2.38$ & 48.15 & 53.98 & $+5.36$ \\
Video, 1,000 frames & 87.14 & 98.60 & $+11.28$ & 140.76 & 159.37 & $+17.81$ \\
\bottomrule}
\endgroup
\par\medskip
\textbf{Scope.} We evaluate kinematics on N1 and tracking on G1. Some uncorrected N1 poses exhibit hand--body intersections.

%% file: main.bib
@article{loper2015smpl,
  author = {Loper, Matthew and Mahmood, Naureen and Romero, Javier and Pons-Moll, Gerard and Black, Michael J.},
  title = {{SMPL: A Skinned Multi-Person Linear Model}},
  journal = {ACM Transactions on Graphics},
  year = {2015},
  volume = {34},
  number = {6},
  pages = {1--16},
  doi = {10.1145/2816795.2818013}
}

@inproceedings{shin2024wham,
  author = {Shin, Soyong and Kim, Juyong and Halilaj, Eni and Black, Michael J.},
  title = {{WHAM: Reconstructing World-Grounded Humans with Accurate 3D Motion}},
  booktitle = {Proceedings of the IEEE/CVF Conference on Computer Vision and Pattern Recognition (CVPR)},
  year = {2024},
  pages = {2070--2080},
  doi = {10.1109/cvpr52733.2024.00202}
}

@inproceedings{shen2024gvhmr,
  author = {Shen, Zehong and Pi, Huaijin and Xia, Yan and Cen, Zhi and Peng, Sida and Hu, Zechen and Bao, Hujun and Hu, Ruizhen and Zhou, Xiaowei},
  title = {{World-Grounded Human Motion Recovery via Gravity-View Coordinates}},
  booktitle = {SIGGRAPH Asia 2024 Conference Papers},
  year = {2024},
  pages = {1--11},
  doi = {10.1145/3680528.3687565}
}

@inproceedings{wang2024tram,
  author = {Wang, Yufu and Wang, Ziyun and Liu, Lingjie and Daniilidis, Kostas},
  title = {{TRAM: Global Trajectory and Motion of 3D Humans from in-the-Wild Videos}},
  booktitle = {Computer Vision -- ECCV 2024},
  year = {2024},
  pages = {467--487},
  doi = {10.1007/978-3-031-73247-8_27}
}

@inproceedings{iqbal2025genmo,
    author    = {Li, Jiefeng and Cao, Jinkun and Zhang, Haotian and Rempe, Davis and Kautz, Jan and Iqbal, Umar and Yuan, Ye},
    title     = {{GENMO: A GENeralist Model for Human MOtion}},
    booktitle = {Proceedings of the IEEE/CVF International Conference on Computer Vision (ICCV)},
    month     = {October},
    year      = {2025},
    pages     = {11766--11776}
}

@inproceedings{tevet2023mdm,
  author = {Guy Tevet and Sigal Raab and Brian Gordon and Yonatan Shafir and Daniel Cohen-Or and Amit H. Bermano},
  title = {Human Motion Diffusion Model},
  booktitle = {International Conference on Learning Representations (ICLR)},
  year = {2023},
  url = {https://openreview.net/forum?id=SJ1kSyO2jwu}
}

@inproceedings{ze2025gmr,
  author = {Ara{\'u}jo, Jo{\~a}o Pedro and Ze, Yanjie and Xu, Pei and Wu, Jiajun and Liu, C. Karen},
  title = {{Retargeting Matters: General Motion Retargeting for Humanoid Motion Tracking}},
  booktitle = {2026 IEEE International Conference on Robotics and Automation (ICRA)},
  year = {2026},
  pages = {6097--6104},
  doi = {10.1109/icra57385.2026.11697263}
}

@inproceedings{omniretarget2025,
  author = {Yang, Lujie and Huang, Xiaoyu and Wu, Zhen and Kanazawa, Angjoo and Abbeel, Pieter and Sferrazza, Carmelo and Liu, C. Karen and Duan, Rocky and Shi, Guanya},
  title = {{OmniRetarget: Interaction-Preserving Data Generation for Humanoid Whole-Body Loco-Manipulation and Scene Interaction}},
  booktitle = {2026 IEEE International Conference on Robotics and Automation (ICRA)},
  year = {2026},
  pages = {11691--11698},
  doi = {10.1109/icra57385.2026.11696487}
}

@article{su2024roformer,
  author = {Su, Jianlin and Ahmed, Murtadha and Lu, Yu and Pan, Shengfeng and Bo, Wen and Liu, Yunfeng},
  title = {{RoFormer: Enhanced transformer with Rotary Position Embedding}},
  journal = {Neurocomputing},
  year = {2024},
  volume = {568},
  pages = {127063},
  doi = {10.1016/j.neucom.2023.127063}
}

@article{raffel2020t5,
  author  = {Colin Raffel and Noam Shazeer and Adam Roberts and Katherine Lee and Sharan Narang and Michael Matena and Yanqi Zhou and Wei Li and Peter J. Liu},
  title   = {Exploring the Limits of Transfer Learning with a Unified Text-to-Text Transformer},
  journal = {Journal of Machine Learning Research},
  year    = {2020},
  volume  = {21},
  number  = {140},
  pages   = {1--67},
  url     = {https://jmlr.org/papers/v21/20-074.html}
}

@inproceedings{kaufmann2023emdb,
    author    = {Kaufmann, Manuel and Song, Jie and Guo, Chen and Shen, Kaiyue and Jiang, Tianjian and Tang, Chengcheng and Z\'arate, Juan Jos\'e and Hilliges, Otmar},
    title     = {{EMDB: The Electromagnetic Database of Global 3D Human Pose and Shape in the Wild}},
    booktitle = {Proceedings of the IEEE/CVF International Conference on Computer Vision (ICCV)},
    month     = {October},
    year      = {2023},
    pages     = {14632--14643}
}

@inproceedings{vonmarcard20183dpw,
  author = {von Marcard, Timo and Henschel, Roberto and Black, Michael J. and Rosenhahn, Bodo and Pons-Moll, Gerard},
  title = {{Recovering Accurate 3D Human Pose in the Wild Using IMUs and a Moving Camera}},
  booktitle = {Computer Vision -- ECCV 2018},
  year = {2018},
  pages = {614--631},
  doi = {10.1007/978-3-030-01249-6_37}
}

@inproceedings{guo2022humanml3d,
  author = {Guo, Chuan and Zou, Shihao and Zuo, Xinxin and Wang, Sen and Ji, Wei and Li, Xingyu and Cheng, Li},
  title = {{Generating Diverse and Natural 3D Human Motions from Text}},
  booktitle = {Proceedings of the IEEE/CVF Conference on Computer Vision and Pattern Recognition (CVPR)},
  year = {2022},
  pages = {5142--5151},
  doi = {10.1109/cvpr52688.2022.00509}
}

@inproceedings{motionpro,
    author    = {Ren, Shenghao and Lu, Yi and Huang, Jiayi and Zhao, Jiayi and Zhang, He and Yu, Tao and Shen, Qiu and Cao, Xun},
    title     = {{MotionPRO: Exploring the Role of Pressure in Human MoCap and Beyond}},
    booktitle = {Proceedings of the IEEE/CVF Conference on Computer Vision and Pattern Recognition (CVPR)},
    month     = {June},
    year      = {2025},
    pages     = {27760--27770}
}

@inproceedings{yuan2022glamr,
  author = {Yuan, Ye and Iqbal, Umar and Molchanov, Pavlo and Kitani, Kris and Kautz, Jan},
  title = {{GLAMR: Global Occlusion-Aware Human Mesh Recovery With Dynamic Cameras}},
  booktitle = {Proceedings of the IEEE/CVF Conference on Computer Vision and Pattern Recognition (CVPR)},
  year = {2022},
  pages = {11038--11049}
}

@inproceedings{ye2023slahmr,
  author = {Ye, Vickie and Pavlakos, Georgios and Malik, Jitendra and Kanazawa, Angjoo},
  title = {{Decoupling Human and Camera Motion From Videos in the Wild}},
  booktitle = {Proceedings of the IEEE/CVF Conference on Computer Vision and Pattern Recognition (CVPR)},
  year = {2023},
  pages = {21222--21232}
}

@inproceedings{chen2023mld,
  author = {Chen, Xin and Jiang, Biao and Liu, Wen and Huang, Zilong and Fu, Bin and Chen, Tao and Yu, Gang},
  title = {{Executing Your Commands via Motion Diffusion in Latent Space}},
  booktitle = {Proceedings of the IEEE/CVF Conference on Computer Vision and Pattern Recognition (CVPR)},
  year = {2023},
  pages = {18000--18010}
}

@inproceedings{guo2024momask,
  author = {Guo, Chuan and Mu, Yuxuan and Javed, Muhammad Gohar and Wang, Sen and Cheng, Li},
  title = {{MoMask: Generative Masked Modeling of 3D Human Motions}},
  booktitle = {Proceedings of the IEEE/CVF Conference on Computer Vision and Pattern Recognition (CVPR)},
  year = {2024},
  pages = {1900--1910}
}

@inproceedings{luo2023phc,
  author = {Luo, Zhengyi and Cao, Jinkun and Winkler, Alexander and Kitani, Kris and Xu, Weipeng},
  title = {{Perpetual Humanoid Control for Real-time Simulated Avatars}},
  booktitle = {Proceedings of the IEEE/CVF International Conference on Computer Vision (ICCV)},
  year = {2023},
  pages = {10895--10904}
}

@inproceedings{zhang2024lmm,
  author = {Zhang, Mingyuan and Jin, Daisheng and Gu, Chenyang and Hong, Fangzhou and Cai, Zhongang and Huang, Jingfang and Zhang, Chongzhi and Guo, Xinying and Yang, Lei and He, Ying and Liu, Ziwei},
  title = {{Large Motion Model for Unified Multi-modal Motion Generation}},
  booktitle = {Computer Vision -- ECCV 2024},
  year = {2024},
  pages = {397--421},
  doi = {10.1007/978-3-031-72624-8_23}
}

@inproceedings{he2024h2o,
  author = {He, Tairan and Luo, Zhengyi and Xiao, Wenli and Zhang, Chong and Kitani, Kris and Liu, Changliu and Shi, Guanya},
  title = {{Learning Human-to-Humanoid Real-Time Whole-Body Teleoperation}},
  booktitle = {2024 IEEE/RSJ International Conference on Intelligent Robots and Systems (IROS)},
  year = {2024},
  pages = {8944--8951},
  doi = {10.1109/iros58592.2024.10801984}
}

@inproceedings{zhou2019continuity,
  author = {Zhou, Yi and Barnes, Connelly and Lu, Jingwan and Yang, Jimei and Li, Hao},
  title = {{On the Continuity of Rotation Representations in Neural Networks}},
  booktitle = {Proceedings of the IEEE/CVF Conference on Computer Vision and Pattern Recognition (CVPR)},
  year = {2019},
  pages = {5738--5746},
  doi = {10.1109/cvpr.2019.00589}
}

@inproceedings{he2024omnih2o,
  author = {He, Tairan and Luo, Zhengyi and He, Xialin and Xiao, Wenli and Zhang, Chong and Zhang, Weinan and Kitani, Kris M. and Liu, Changliu and Shi, Guanya},
  title = {{OmniH2O: Universal and Dexterous Human-to-Humanoid Whole-Body Teleoperation and Learning}},
  booktitle = {Proceedings of The 8th Conference on Robot Learning},
  volume = {270},
  series = {Proceedings of Machine Learning Research},
  pages = {1516--1540},
  year = {2025}
}

@inproceedings{ho2020ddpm,
  author = {Ho, Jonathan and Jain, Ajay and Abbeel, Pieter},
  title = {{Denoising Diffusion Probabilistic Models}},
  booktitle = {Advances in Neural Information Processing Systems},
  volume = {33},
  year = {2020},
  pages = {6840--6851}
}

@article{ho2022cfg,
  author = {Ho, Jonathan and Salimans, Tim},
  title = {{Classifier-Free Diffusion Guidance}},
  journal = {arXiv preprint arXiv:2207.12598},
  year = {2022},
  url = {https://arxiv.org/abs/2207.12598}
}

@inproceedings{song2021ddim,
  author = {Song, Jiaming and Meng, Chenlin and Ermon, Stefano},
  title = {{Denoising Diffusion Implicit Models}},
  booktitle = {International Conference on Learning Representations (ICLR)},
  year = {2021},
  url = {https://openreview.net/forum?id=St1giarCHLP}
}

@article{zhao2026make,
  author = {Zhao, Qingrui and Yang, Kaiyue and Wang, Xiyu and Zhao, Shiqi and Lu, Yi and Zhang, Xinfang and Yin, Wei and Shen, Qiu and Long, Xiao-Xiao and Cao, Xun},
  title = {{Make Tracking Easy: Neural Motion Retargeting for Humanoid Whole-body Control}},
  journal = {arXiv preprint arXiv:2603.22201v1},
  year = {2026},
  url = {https://arxiv.org/abs/2603.22201v1}
}

@article{cao2026unifiedmotionretargetinghumanoids,
  author = {Cao, Hanyang and Fang, Yuetong and Kwon, Taesoo and Yu, Runyi and Ma, Ji and Tan, Jing and Zhou, Yangchen and Du, Baoze and Gu, Yi and Gao, Yukang and Dai, Ruoli and Han, Lei and Xu, Renjing},
  title = {{Unified Motion Retargeting for Humanoids with Learned Point Cloud Correspondence}},
  journal = {arXiv preprint arXiv:2609.02134},
  year = {2026},
  url = {https://arxiv.org/abs/2609.02134}
}

@inproceedings{black2023bedlam,
  author = {Black, Michael J. and Patel, Priyanka and Tesch, Joachim and Yang, Jinlong},
  title = {{BEDLAM: A Synthetic Dataset of Bodies Exhibiting Detailed Lifelike Animated Motion}},
  booktitle = {Proceedings of the IEEE/CVF Conference on Computer Vision and Pattern Recognition (CVPR)},
  year = {2023},
  pages = {8726--8737}
}

@inproceedings{tseng2023edge,
  author = {Tseng, Jonathan and Castellon, Rodrigo and Liu, C. Karen},
  title = {{EDGE: Editable Dance Generation From Music}},
  booktitle = {Proceedings of the IEEE/CVF Conference on Computer Vision and Pattern Recognition (CVPR)},
  year = {2023},
  pages = {448--458}
}

@article{ionescu2014h36m,
  author = {Ionescu, Catalin and Papava, Dragos and Olaru, Vlad and Sminchisescu, Cristian},
  title = {{Human3.6M: Large Scale Datasets and Predictive Methods for 3D Human Sensing in Natural Environments}},
  journal = {IEEE Transactions on Pattern Analysis and Machine Intelligence},
  volume = {36},
  number = {7},
  pages = {1325--1339},
  year = {2014},
  doi = {10.1109/tpami.2013.248}
}

@article{luo2026sonic,
  author = {Luo, Zhengyi and Yuan, Ye and Wang, Tingwu and Li, Chenran and Castañeda, Fernando and Chen, Sirui and Cao, Zi-Ang and Li, Jiefeng and Minor, David and Ben, Qingwei and Park, Jinhyung and Sami, David and Wang, Zi and Da, Xingye and Ding, Runyu and Hogg, Cyrus and Song, Lina and Lim, Edy and Jeong, Eugene and He, Tairan and Xue, Haoru and Xiao, Wenli and Yuen, Simon and Kautz, Jan and Chang, Yan and Iqbal, Umar and Fan, Linxi “Jim” and Zhu, Yuke},
  title = {{SONIC: Supersizing motion tracking for natural humanoid whole-body control}},
  journal = {Science Robotics},
  volume = {11},
  number = {117},
  pages = {eaed4592},
  year = {2026},
  doi = {10.1126/scirobotics.aed4592}
}

@inproceedings{teed2021droid,
  author = {Teed, Zachary and Deng, Jia},
  title = {{DROID-SLAM: Deep Visual SLAM for Monocular, Stereo, and RGB-D Cameras}},
  booktitle = {Advances in Neural Information Processing Systems},
  volume = {34},
  year = {2021},
  pages = {16558--16569}
}

@article{beyondretarget,
  author = {Xiong, Tianyu and Lu, Yi and Wang, Jinrui and Liang, Ziqi and Lei, Dandan and Zhou, Xiaoyang and Long, Xiao-xiao and Shen, Qiu and Cao, Xun},
  title = {{BeyondRetarget: Learning Executable Humanoid Motions Directly from Monocular Video}},
  journal = {arXiv preprint arXiv:2609.29850},
  year = {2026},
  doi = {10.48550/arXiv.2609.29850}
}

@article{xie2026textop,
 author={Xie, Weiji and Zheng, Jiakun and Han, Jinrui and Shi, Jiyuan and Zhang, Weinan and Bai, Chenjia and Li, Xuelong},
 title={{TextOp}: Real-time Interactive Text-Driven Humanoid Robot Motion Generation and Control},
 journal={arXiv preprint arXiv:2602.07439},
 year={2026}
}

@article{huang2026partigen,
 author={Huang, Chuxuan and Cao, Zhanxiang and Zhan, Tianyue and Li, Haoyang and Zhang, Yang and Yan, Liyun and Ming, Chenlin and Zhu, Keqi and Chen, Yizhi and Fu, Shengcheng and Zhou, Zihao and Peng, Xinyi and Zhang, Kaixuan and Xing, Boyang and Bao, Jiawei and Yang, Yang and Gao, Yue},
 title={{PartiGen}: Part-Aware Representations for Language-Conditioned Humanoid Motion Generation},
 journal={arXiv preprint arXiv:2610.13373},
 year={2026}
}

@inproceedings{nichol2021improved,
  author = {Nichol, Alexander Quinn and Dhariwal, Prafulla},
  title = {{Improved Denoising Diffusion Probabilistic Models}},
  booktitle = {Proceedings of the 38th International Conference on Machine Learning},
  series = {Proceedings of Machine Learning Research},
  volume = {139},
  pages = {8162--8171},
  year = {2021},
  url = {https://proceedings.mlr.press/v139/nichol21a.html}
}

@inproceedings{li2021aist,
  author = {Li, Ruilong and Yang, Shan and Ross, David A. and Kanazawa, Angjoo},
  title = {{AI Choreographer: Music Conditioned 3D Dance Generation with AIST++}},
  booktitle = {Proceedings of the IEEE/CVF International Conference on Computer Vision (ICCV)},
  year = {2021},
  pages = {13401--13412}
}

@misc{xiong2026trackback,
      title={TrackBack: Improving Humanoid Motion Executability via Closed-Loop Execution Feedback}, 
      author={Tianyu Xiong and Yi Lu and Qingrui Zhao and Xiao-Xiao Long and Qiu Shen and Xun Cao},
      year={2026},
      eprint={2612.16392},
      archivePrefix={arXiv},
      primaryClass={cs.RO},
      url={https://arxiv.org/abs/2612.16392}, 
}
